\documentclass{article} 
\PassOptionsToPackage{table}{xcolor}
\usepackage{iclr2027_conference,times}

\usepackage{amsmath,amsfonts,bm}

\def\eqref#1{equation~\ref{#1}}

\def\1{\bm{1}}

\DeclareMathAlphabet{\mathsfit}{\encodingdefault}{\sfdefault}{m}{sl}
\SetMathAlphabet{\mathsfit}{bold}{\encodingdefault}{\sfdefault}{bx}{n}

\usepackage{hyperref}
\usepackage{url}

\usepackage{graphicx}
\usepackage{amsmath}
\usepackage{booktabs}
\usepackage{adjustbox}
\usepackage{xcolor}
\usepackage{multirow}
\usepackage{wrapfig}
\usepackage{caption}
\usepackage{algorithm}
\usepackage{algpseudocode}
\usepackage{amsmath}
\usepackage{amssymb}

\definecolor{mainutility}{RGB}{232,245,233}
\definecolor{mainsum}{RGB}{232,245,233}
\newcolumntype{Y}{>{\columncolor{mainutility}}c}
\newcolumntype{Z}{>{\columncolor{mainsum}}c}

\title{Propose-and-Refine: Multi-Turn LLM Routing for Long-Horizon Tasks with Virtual-Rollout MCTS}

\author{%
Hui Liu\textsuperscript{1},\enspace Bin Zou\textsuperscript{2},\enspace Kecheng Chen\textsuperscript{3},\enspace Shunquan Tan\textsuperscript{4},\enspace Haoliang Li\textsuperscript{1} \\[7pt]
\small \textsuperscript{1}\,City University of Hong Kong\hspace{1.4em}%
\textsuperscript{2}\,University of Hong Kong \\[2pt]
\small \textsuperscript{3}\,Huawei Technologies Ltd.\hspace{1.4em}%
\textsuperscript{4}\,Shenzhen MSU-BIT University
}

\iclrfinalcopy 
\begin{document}

\maketitle

\begin{abstract}
Large language models (LLMs) are increasingly deployed for long-horizon tasks, where inference costs accumulate over multiple turns and different turns may require different model capabilities. Unlike episode-level routing, multi-turn routing selects a model at each interaction step to better balance performance and cost under user preferences. However, learning effective multi-turn routers remains challenging because the long-term value of a routing action depends on future routing plans, and high-quality supervision is difficult to obtain under a limited real-environment rollout budget. We propose ProRe, a propose-and-refine multi-turn routing framework. At each state, a generative proposer samples routing plans composed of variable-duration macro-actions, and a plan-conditioned refiner ranks them by predicted terminal performance and cumulative cost under a user-specified preference, thereby incorporating future information into the current decision. To train ProRe efficiently, we introduce OnVir, an online data-collection strategy that replaces real-environment rollouts in Monte Carlo tree search (MCTS) with ProRe-generated virtual rollouts, discovering higher-quality routing trajectories under a fixed sampling budget. Extensive experiments show that ProRe and OnVir jointly improve routing performance across diverse long-horizon tasks and user preferences.




\end{abstract}
\section{Introduction}
\label{sec:introduction}
Large language models (LLMs) are increasingly deployed in consumer and enterprise applications~\citep{appelmccrorytamkin2025geoapi}. However, their capabilities and inference costs vary substantially across tasks and queries due to differences in model scale and reasoning effort~\citep{hu2024routerbench,huang2026vl}. Users may also hold heterogeneous preferences over the trade-off between performance and cost~\citep{frugalgpt,graphrouter}. This challenge is particularly salient for long-horizon tasks such as software engineering~\citep{swe} and deep research~\citep{hle}, which require multi-step interactions and accumulate inference costs over time. Always invoking the strongest model can be prohibitively expensive, whereas relying exclusively on cheaper models may compromise performance. This trade-off motivates LLM routing, which selects models from a candidate pool according to user preferences~\citep{mtrouter,ma2026mmr}.

Existing LLM routing methods primarily focus on episode-level routing, choosing one model from the initial query for the entire episode. They either directly predict a suitable model~\citep{routerdc,capabilityrouter} or maximize a preference-aware utility based on estimated performance and cost~\citep{acl2026task}. Such static routing is inherently suboptimal for long-horizon tasks because different turns may require different model capabilities. Multi-turn routing instead adaptively selects a model at each interaction step~\citep{DialRouter}. Existing approaches typically formulate this process as a Markov decision process (MDP), where each action selects a model at a given interaction step. They collect training trajectories using behavior policies such as Monte Carlo tree search (MCTS)~\citep{mctssurvey} or heuristic strategies including single-model execution and random switching, and then train the router using imitation learning~\citep{ross2011reduction}, offline Q-learning~\citep{clifton2020q}, or outcome regression~\citep{mtrouter}.

\begin{figure*}[t]
\centering
\includegraphics[width=0.89\linewidth]{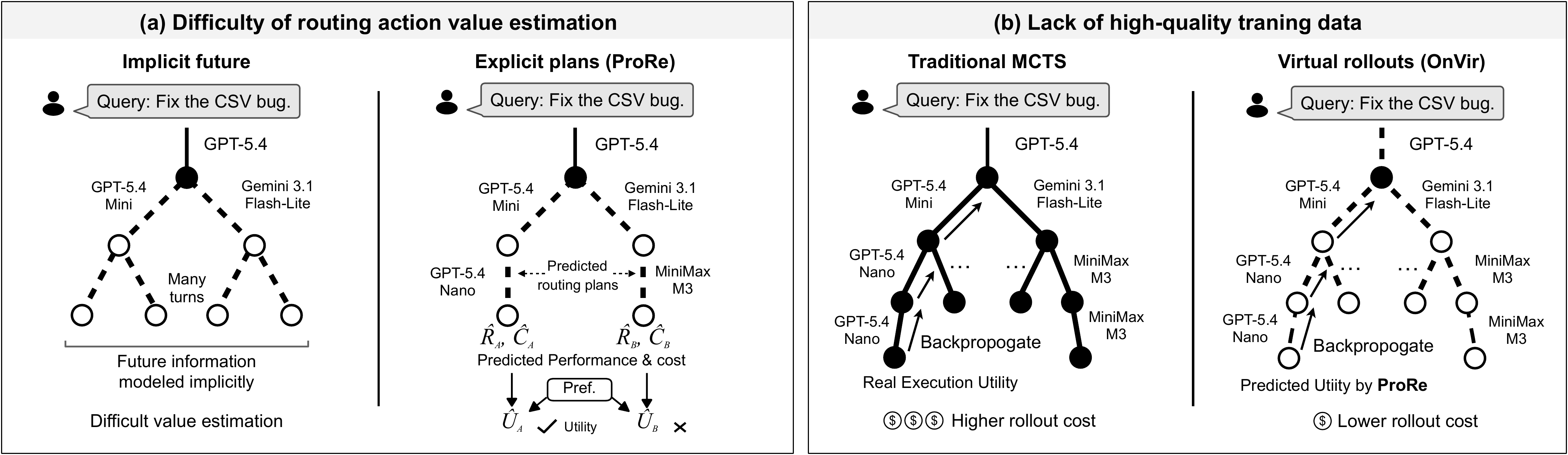}
\caption{Challenges in multi-turn LLM routing. (a) Predicting long-horizon action values is difficult because existing routers consider future information only implicitly, whereas ProRe explicitly proposes complete future routing plans and evaluates them using predicted performance, cost, and user preference. (b) Traditional MCTS relies on costly real-environment rollouts to evaluate candidate branches, whereas OnVir replaces them with virtual rollouts, enabling cheaper exploration.}
\vspace{-17pt}
\label{fig:motivation}
\end{figure*}

Nevertheless, as shown in Fig.~\ref{fig:motivation}, learning effective multi-turn routers poses two key challenges. First, estimating long-horizon action values is difficult because the value depends on both the current state and subsequent routing plans, complicating the performance--cost trade-off. Existing multi-turn routers capture this dependence only implicitly and do not explicitly consider long-horizon information when selecting the current action~\citep{hafner2019dream,ding2025understanding}. Second, acquiring high-quality supervision under a limited sampling budget is difficult. While search-based behavior policies such as MCTS can outperform heuristics, evaluating candidate branches requires costly rollouts to task completion. Because the search space grows exponentially with the task horizon, fixed-budget search offers limited coverage and may yield suboptimal training trajectories. This behavior--expert gap causes imitation learning and outcome regression to inherit the suboptimality of logged trajectories~\citep{rajaraman2020toward}, while offline Q-learning is additionally susceptible to out-of-distribution value-estimation errors that compound through bootstrapping~\citep{qu2025latent}.

To this end, we propose \textbf{Pro}pose-and-\textbf{Re}fine (ProRe), a multi-turn routing framework comprising a generative proposer and a plan-conditioned refiner. Given the current interaction state and a user-specified cost--performance preference, the proposer samples multiple complete routing plans. Inspired by action chunking~\citep{act}, each plan consists of variable-duration macro-actions that specify a model and the number of consecutive execution turns, reducing the frequency of routing decisions. The refiner ranks these plans by predicting terminal performance and cumulative inference cost, then combines them under the specified preference. ProRe executes the first macro-action of the highest-ranked plan and replans from the resulting state until task completion or budget exhaustion. This planning process thus explicitly incorporates long-horizon information by comparing possible future routing plans before acting. To collect high-quality training trajectories, we introduce OnVir, an online data-collection strategy that augments MCTS with virtual rollouts. OnVir bootstraps ProRe from heuristic single-model trajectories and then performs multi-round collection. In each round, MCTS selects and expands routing actions, after which the proposer generates a completion from the resulting leaf, and the refiner predicts its utility for backpropagation. This virtual rollout avoids costly real-environment rollouts while updating node statistics. After $S_V$ simulations, OnVir samples the root macro-action from virtual visit counts and executes it in the real environment. The resulting real trajectories are added to a cumulative dataset for improving ProRe at the end of each round. By integrating MCTS with virtual rollouts generated and evaluated by the evolving ProRe, OnVir can discover higher-quality routing trajectories under a fixed environment-interaction budget. Extensive experiments across diverse tasks and user preferences show that ProRe and OnVir jointly improve routing performance and achieve favorable performance--cost trade-offs.

Our contributions are threefold.
\begin{itemize}
    \item We introduce ProRe, a multi-turn routing framework that proposes and refines routing plans, enabling each routing action to be evaluated under explicit future information.
    \item We develop OnVir, an online data-collection strategy that augments MCTS with virtual rollouts generated and evaluated by an evolving ProRe, improving training-trajectory quality under a fixed environment-interaction budget.
    \item We conduct extensive experiments across diverse tasks and preferences, showing  ProRe and OnVir jointly improve routing performance and produce higher-quality training data.
\end{itemize}

\section{Related Work}
\label{sec:related}
\textbf{Episode-level LLM Routing.}
Episode-level (single-turn) routing selects one LLM from a candidate pool at the start of an episode and keeps it fixed, conditioned on user preferences. Early work primarily maximizes task performance~\citep{jiang2023llm,aai2026prism}, whereas recent work increasingly emphasizes the trade-off between performance and inference cost as model capabilities diversify and costs rise~\citep{zhang2023ecoassistant,hybridllm}. Existing approaches generally fall into two categories. The first directly predicts a suitable model using a fine-tuned lightweight encoder such as BERT~\citep{routerdc,srivatsa2024harnessing,graphrouter} or a fine-tuned LLM~\citep{routerr1,capabilityrouter}, or employs a model cascade~\citep{frugalgpt,C2MAB-V}. The second trains a query-specific performance and cost estimator for each model and selects the model that maximizes a user-specified utility~\citep{omnirouter,acl2026task,cheng2024enabling}, enabling finer control over user preferences. ProRe integrates these paradigms through a two-stage design in which a proposer first generates multiple plausible routing plans to narrow the search space, and the refiner's performance and cost estimators then re-rank the candidates.

\textbf{Multi-turn LLM Routing.}
LLMs are increasingly used for long-horizon tasks such as software engineering~\citep{swe} and deep research~\citep{hle}, which involve multi-step interactions and accumulate inference costs over turns. Because different interaction steps may require different model capabilities, episode-level routing can be suboptimal. Multi-turn routing, therefore, adaptively selects a model at each interaction step~\citep{aai2026prism}. Existing methods typically formulate routing as a Markov decision process (MDP), where each action selects a model at each step. They differ primarily in their behavior policies for trajectory collection and their learning objectives. For example, MTRouter~\citep{mtrouter} collects trajectories using heuristic strategies, including single-model execution and random switching, and trains a state--action outcome regressor using terminal utility as supervision. DialRouter~\citep{DialRouter} uses MCTS to search for high-utility trajectories and trains the router via imitation learning, whereas SeqRouter~\citep{seqroute} adopts offline Q-learning. Despite their effectiveness, these methods still face challenges in estimating long-horizon action values and obtaining high-quality training trajectories under limited environment rollout budgets.
\section{Method}
\label{sec:method}
\begin{figure*}[t]
\centering
\includegraphics[width=\linewidth]{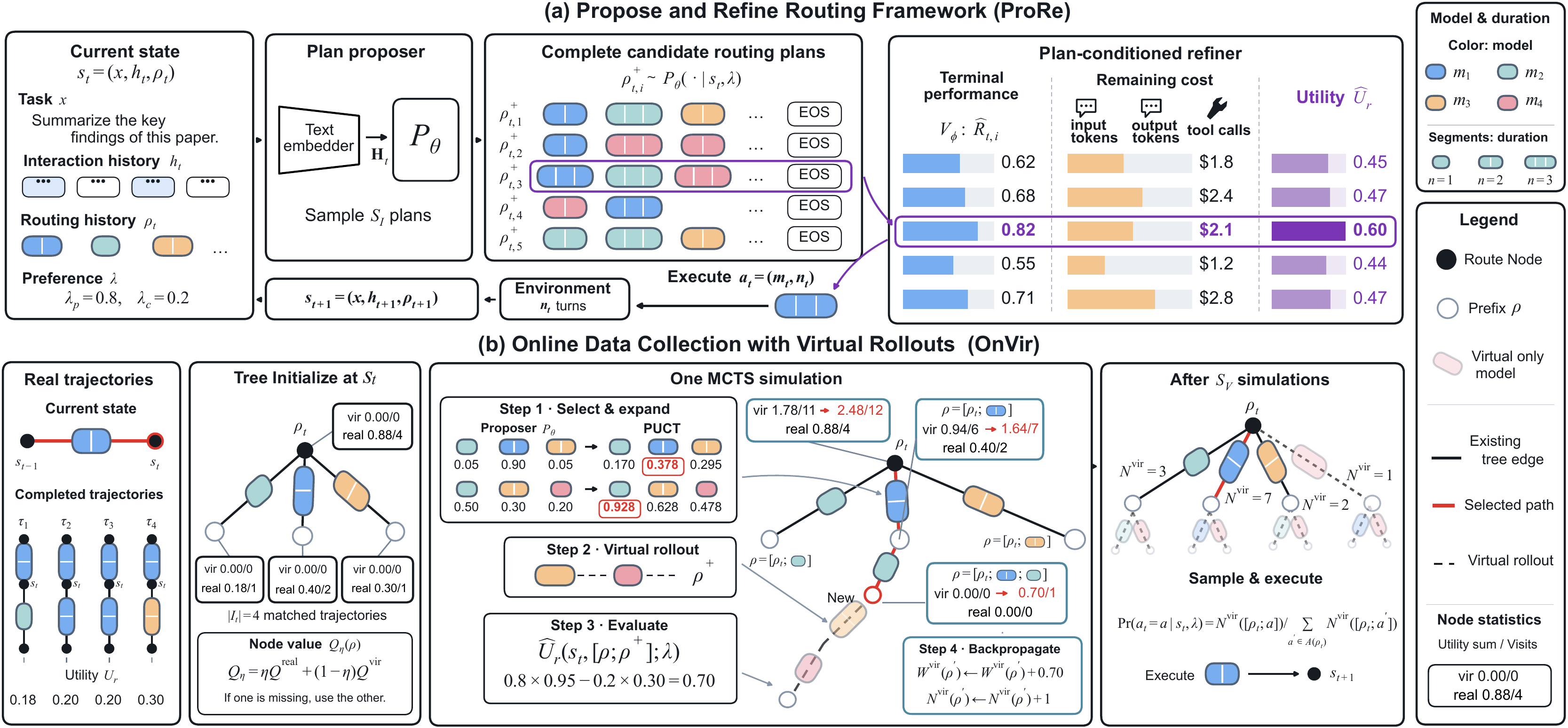}
\caption{Overview of ProRe and OnVir. (a) At state $s_t$, the proposer samples $S_I$ complete routing plans. The refiner predicts terminal performance and remaining input, output, and tool costs. ProRe then executes the first macro-action of the highest-utility plan. (b) At each state, OnVir initializes a prefix tree from completed trajectories, runs MCTS with selection, expansion, and virtual rollouts. The proposer generates a completion for the leaf, the refiner evaluates it, and the predicted utility is backpropagated. The next macro-action is sampled from virtual visit counts.}
\vspace{-15pt}
\label{fig:method}
\end{figure*}

As illustrated in Fig.~\ref{fig:method}, we propose Propose-and-Refine (ProRe), a routing framework with a generative plan proposer and a plan-conditioned refiner, and OnVir, an online data-collection strategy that augments MCTS with virtual rollouts to collect high-quality training trajectories. The remainder of this section is organized as follows: Sec.~\ref{sec:problem-formulation} formulates multi-turn routing, while Secs.~\ref{sec:prore} and \ref{sec:onvir} describe ProRe and OnVir, respectively.

\subsection{Problem Formulation}
\label{sec:problem-formulation}
We consider long-horizon tasks in which an agent interacts with an environment for at most $L$ turns. Let $\mathcal{M}=\{m_1,\ldots,m_K\}$ denote a pool of LLMs with heterogeneous capabilities and inference costs. We index routing steps by $t$ and environment turns by $\ell$. At routing step $t$, the router observes $s_t=(x,h_t,\rho_t)$, where $x$ is the task, $h_t$ is the interaction history, and $\rho_t=(a_0,\ldots,a_{t-1})$ is the executed routing history. Following ACT~\citep{act}, we represent each routing decision as a variable-duration macro-action $a_t=(m_t,n_t)$, where $m_t\in\mathcal{M}$ and $n_t\in\{1,\ldots,N\}$, which reduces routing frequency while retaining flexible model switching. Let $\mathcal{A}$ denote the action space, with $|\mathcal{A}|=KN$. The selected model $m_t$ is invoked for up to $n_t$ consecutive environment turns, subject to task termination and the remaining turn budget. For simplicity, $n_t$ also denotes the realized duration after truncation. Executing $a_t$ induces the next routing state $s_{t+1}\sim P(\cdot\mid s_t,a_t)$. A future routing plan from $s_t$ is denoted by $\rho_t^{+}=(a_t,\ldots,a_{T_t-1})$, containing $T_t-t$ macro-actions. Let $\lambda=(\lambda_p,\lambda_c)$ denote the user's performance--cost preference, with $\lambda_p,\lambda_c\geq 0$ and $\lambda_p+\lambda_c=1$. For a completed trajectory $\tau$ with $T_\tau$ macro-actions and $L_\tau=\sum_{t=0}^{T_\tau-1}n_t\leq L$ turns, we define
\begin{equation}
U_r(\tau;\lambda)
=
\lambda_p\operatorname{Norm}_R\!\left(R(\tau)\right)-
\lambda_c\operatorname{Norm}_C\!\left(C_r(\tau)\right),
\label{eq:utility}
\end{equation}
where $R(\tau)$ is terminal task performance and $C_r(\tau)=\sum_{\ell=0}^{L_\tau-1}c_{\ell,r}$ is total inference cost. The benchmark-specific operators $\operatorname{Norm}_R$ and $\operatorname{Norm}_C$ apply min--max normalization to performance and log-transformed cost, respectively. The per-turn cost $c_{\ell,r}$ includes input- and output-token charges and, when applicable, tool-call charges; the prompt-cache hit rate $r$ determines the effective input-token price. Our objective is to learn a preference-conditioned routing policy $\pi_\theta(a_t\mid s_t,\lambda)$ that maximizes expected utility, $\pi_\theta^\star\in\arg\max_{\pi_\theta}\mathbb{E}_{\tau\sim p_{\pi_\theta}(\tau\mid\lambda)}[U_r(\tau;\lambda)]$.

\subsection{Propose-and-Refine Routing Framework}
\label{sec:prore}
Estimating an action's long-horizon value requires accounting for subsequent routing plans $\rho_t^{+}$ beyond the current state $s_t$. ProRe instead generates complete routing plans and evaluates them by separately predicting terminal performance and inference cost. Full architectural details of these components are deferred to Appendix~\ref{sec:app-implementationProRe}.

We encode the task and interaction history with a text embedder, truncating the interaction history to at most $L_h$ turns. The task and retained history are encoded independently and projected into a shared $d$-dimensional space, yielding a task token $\mathbf{x}\in\mathbb{R}^d$ and history tokens $\mathbf{h}_t\in\mathbb{R}^{L_h\times d}$. If fewer than $L_h$ turns are observed, we zero-pad the history to length $L_h$. Let $\mathcal{V}_m=\mathcal{M}\cup\{\mathrm{EOS}\}$ and $\mathcal{V}_n=\{1,\ldots,N\}$ denote the model and duration vocabularies, where $\mathrm{EOS}$ marks the end of a plan. Each macro-action is $a_j=(m_j,n_j)$ for routing step $j$, with $m_j\in\mathcal{M}$ and $n_j\in\mathcal{V}_n$. For an executed macro-action $a_j$ with $j<t$, we represent it by the sum of learned model, duration, and positional embeddings, plus a projection of observed usage:
\begin{equation}
\mathbf{a}_j
=
\mathbf{m}_{m_j}
+
\mathbf{n}_{n_j}
+
\mathbf{e}^{\mathrm{pos}}_j
+
g\!\left(\log(1+\mathbf{u}_j)\right),
\label{eq:action-embedding}
\end{equation}
where $\mathbf{m}_{m_j}$ and $\mathbf{n}_{n_j}$ are learned embeddings for model $m_j$ and duration $n_j$ from $\mathcal{V}_m$ and $\mathcal{V}_n$, $\mathbf{e}^{\mathrm{pos}}_j$ is a positional embedding, $\mathbf{u}_j$ contains input- and output-token counts and, when applicable, billed tool-call counts (e.g., web search in our work). $g$ is a two-layer MLP that maps the cost information to the same dimension as $\mathbf{m}_{m_j}$ and $\mathbf{n}_{n_j}$. For future macro-actions, the usage term is omitted because usage is unobserved. Embedding the executed routing history yields $\boldsymbol{\rho}_t=(\mathbf{a}_0,\ldots,\mathbf{a}_{t-1})$. We further project the preference $\lambda$ into a learned token $\mathbf{e}_\lambda\in\mathbb{R}^d$ and concatenate it with the task, interaction-history, and routing-history representations to obtain conditional information,$\mathbf{H}_t
=
[\mathbf{e}_\lambda;\mathbf{x};\mathbf{h}_t;\boldsymbol{\rho}_t]$ for the subsequent proposer and refiner. A learned $\mathrm{BOS}$ token initializes autoregressive decoding but is not predicted.

\textbf{Generative plan proposer.}
The proposer models an autoregressive distribution $P_\theta(\rho_t^+\mid s_t,\lambda,\rho_t)$ over future routing plans. It uses a Transformer decoder with causal self-attention over the generated prefix and cross-attention to $\mathbf{H}_t$ to obtain the decoder state $\mathbf{z}_j$ at step $j$. Two softmax heads then predict the model and duration of each macro-action:
\begin{equation}
P_\theta(a_j=(m,n)\mid s_t,\lambda,a_{t:j-1})
=
P_\theta^m(m\mid\mathbf{z}_j)
P_\theta^n(n\mid\mathbf{z}_j).
\label{eq:action-factor}
\end{equation}
The termination probability is $P_\theta^m(\mathrm{EOS}\mid\mathbf{z}_j)$, and the duration prediction is ignored when $\mathrm{EOS}$ is selected. The probability of a complete plan factorizes as
\begin{equation}
\small
P_\theta(\rho_t^{+}\mid s_t,\lambda,\rho_t)
=
\prod_{j=t}^{T_t-1}
P_\theta(a_j\mid s_t,\lambda,a_{t:j-1})
\times
P_\theta(\mathrm{EOS}\mid s_t,\lambda,a_{t:T_t-1}),
\label{eq:plan-proposal}
\end{equation}
where decoding terminates upon $\mathrm{EOS}$ or turn budget is exhausted; in the latter case, the terminal $\mathrm{EOS}$ factor is set to one. Sampling from this distribution yields $S_I$ candidate plans, $\mathcal{P}_t=\{\rho_{t,i}^{+}\}_{i=1}^{S_I}$.

\textbf{Plan-conditioned refiner.}
For a candidate future routing plan $\rho_{t,i}^{+}$ for $\rho_t$ at routing state $s_t$, the refiner scores it with a performance predictor $V_\phi$ and a cost predictor $C_\psi$. Let $\boldsymbol{\rho}_{t,i}^{+}$ denote the embeddings of the candidate plan $\rho_{t,i}^{+}$ by applying Eq.~\ref{eq:action-embedding} without the usage term. For performance prediction, $V_\phi$ introduces a learned $\mathrm{CLS}$ token and incorporates future-plan information $\boldsymbol{\rho}_{t,i}^{+}$ and conditioning information $\mathbf{H}_t$ into it through a self-attention Transformer encoder that takes all of them as input. The resulting $\mathrm{CLS}$ representation $\mathbf{v}_{t,i}$ is then processed by a two-layer MLP with GELU activation to predict a normalized terminal performance $\hat{R}_{t,i}$,  clipped to $[0,1]$ during ranking.

For cost prediction, $C_\psi$ first expands each macro-action $(m,n)$ into $n$ unit-duration actions $(m,1)$, yielding an expanded plan $\widehat{\rho}_{t,i}^{+}$ of length $L_{t,i}=\sum_{j=t}^{T_{t,i}-1}n_j$, where $T_{t,i}$ is the number of macro-actions in $\rho_{t,i}^{+}$. It then employs a self-attention Transformer encoder over the conditioning information $\mathbf{H}_t$ and the expanded plan embeddings $\widehat{\boldsymbol{\rho}}_{t,i}^{+}$ to produce per-turn hidden states $\mathbf{C}_{t,i}$, where $\mathbf{C}_{t,i}[\ell]$ denotes the representation of future turn $\ell$ and $\tilde{m}_{t,i,\ell}$ is the model assigned to that turn. For each turn, an MLP predicts log-transformed usage for input tokens, output tokens, and optional tool calls, yielding the nonnegative estimates $\hat{\mathbf{u}}_{t,i,\ell}=(\hat{u}^{\mathrm{in}}_{t,i,\ell},\hat{u}^{\mathrm{out}}_{t,i,\ell},\hat{u}^{\mathrm{tool}}_{t,i,\ell})=\max\{\exp(\operatorname{MLP}_{C}(\mathbf{C}_{t,i}[\ell]))-1,0\}$. This per-turn, token-count-based design has the potential to allow the refiner to evaluate under different cache-hit rates $r$. The predicted remaining cost is
$
\widehat{C}_{r}(s_t,\rho_{t,i}^{+})
=
\sum_{\ell=0}^{L_{t,i}-1}
\left(
\hat{u}^{\mathrm{in}}_{t,i,\ell} p_{\tilde{m}_{t,i,\ell}}^{\mathrm{in}}(r)
+
\hat{u}^{\mathrm{out}}_{t,i,\ell} p_{\tilde{m}_{t,i,\ell}}^{\mathrm{out}}
+
\hat{u}^{\mathrm{tool}}_{t,i,\ell} p^{\mathrm{tool}}
\right),$ where $p_m^{\mathrm{in}}(r)$, $p_m^{\mathrm{out}}$, and $p^{\mathrm{tool}}$ denote the effective input-token, output-token (model $m$), and per-call tool prices. We then combine predicted performance with incurred and predicted future costs by
$\widehat{U}_r(s_t,\rho_{t,i}^{+};\lambda)
=
\lambda_p \hat{R}_{t,i}
-
\lambda_c\operatorname{Norm}_C\!\left(C_r(\rho_t)+\widehat{C}_r(s_t,\rho_{t,i}^{+})\right),
$
where $C_r(\rho_t)$ is the cost incurred by the executed routing history under cache-hit rate $r$. ProRe selects the highest-utility plan $\rho_t^{+,\star}=\arg\max_{\rho_{t,i}^{+}\in\mathcal{P}_t}\widehat{U}_r(s_t,\rho_{t,i}^{+};\lambda)$, executes its first macro-action, and replans after observing the next state. Repeating this process until termination obtains a complete routing trajectory.

\subsection{Online Data Collection with Virtual Rollouts}
\label{sec:onvir}
Collecting high-utility routing trajectories is challenging because the plan space grows exponentially with the plan length $T_t$. MCTS improves exploration but requires costly environment rollouts. OnVir instead replaces environment rollouts with virtual ones: at a leaf, the proposer generates a plausible completion $\rho_t^+$ of the current plan $\rho_t$, and the refiner predicts its utility for backpropagation.

\textbf{Online Collection.}
We collect data over $Q$ rounds. For each preference $\lambda$, we bootstrap ProRe with single-model trajectories and denote the resulting dataset by $\mathcal{D}^{(0)}=\mathcal{D}_0$. At round $q\in\{1,\ldots,Q\}$, we train $P_\theta^q$, $V_\phi^q$, and $C_\psi^q$ on $\mathcal{D}^{(q-1)}$ and freeze them during collection. We then collect $B$ trajectories per task into $D_q$, and each completed one is added to $D_q$ immediately, so later collections in the same round can reuse earlier outcomes, detailed in Appendix.~\ref{sec:app-replay}. After collection, we improve ProRe on all data collected up to round $q$, denoted as $\mathcal{D}^{(q)}=\mathcal{D}^{(q-1)}\cup D_q$. To collect a trajectory for task $x$ at round $q$, at each routing state, OnVir builds a routing-plan prefix tree and selects a macro-action via MCTS with virtual rollouts. Next, we show how these two steps are used to obtain the complete trajectory using $s_t$ as an example and omit the superscript $q$ for brevity.
 
\textbf{Tree Initialization.}
At state $s_t$, OnVir builds a routing-plan prefix tree by taking the executed routing history $\rho_t$ as the root node.  We identify each node by its routing prefix $\rho$. Let $\rho_t^k$ denote a node at depth $k$, formed by appending $k$ future actions to $\rho_t$, i.e., $\rho_t^k=[\rho_t;a_t,\ldots,a_{t+k-1}]$. All nodes share $s_t$ and differ only in their future routing actions. Each node $\rho$ maintains real statistics $(N^{\mathrm{real}}(\rho),W^{\mathrm{real}}(\rho))$ and virtual statistics $(N^{\mathrm{vir}}(\rho),W^{\mathrm{vir}}(\rho))$, where $N$ denotes the visit count and $W$ the cumulative utility. To initialize real statistics, we retrieve completed trajectories with the same task and preference $(x,\lambda)$ from $\mathcal{D}^{(q-1)}\cup D_q$ that visited $s_t$.  Let $\mathcal{I}_t$ be the set of records $(\tau,a)$ such that trajectory $\tau$ executed action $a$ at $s_t$. For the root $\rho_t$, $N^{\mathrm{real}}(\rho_t)=|\mathcal{I}_t|$ is the number of matched trajectories, and $W^{\mathrm{real}}(\rho_t)=\sum_{(\tau,a)\in\mathcal{I}_t}U_r(\tau;\lambda)$ is their cumulative utility. For a first-level child $\rho_t^1=[\rho_t;a]$, $N^{\mathrm{real}}(\rho_t^1)=|\{(\tau,a')\in\mathcal{I}_t\mid a'=a\}|$ is the number of matched trajectories that executed action $a$ at $s_t$, and $W^{\mathrm{real}}(\rho_t^1)=\sum_{(\tau,a')\in\mathcal{I}_t,\;a'=a}U_r(\tau;\lambda)$ is their cumulative utility. Deeper nodes receive no real initialization, as the retrieved records provide evidence only for the action executed at $s_t$. All virtual statistics are initialized to zero.

\textbf{MCTS with Virtual Rollouts.} 
Given the initialized tree, OnVir runs $S_V$ MCTS simulations. Each simulation consists of selection, expansion, a virtual rollout, and backpropagation. Following standard MCTS, $Q$ denotes the mean value of a node. We define $Q^{\mathrm{real}}(\rho)=W^{\mathrm{real}}(\rho)/N^{\mathrm{real}}(\rho)$ and $Q^{\mathrm{vir}}(\rho)=W^{\mathrm{vir}}(\rho)/N^{\mathrm{vir}}(\rho)$, and combine them as $Q_\eta(\rho)=\eta Q^{\mathrm{real}}(\rho)+(1-\eta)Q^{\mathrm{vir}}(\rho)$ when both exist, otherwise using the available one. The total visit count is $N(\rho)=N^{\mathrm{real}}(\rho)+N^{\mathrm{vir}}(\rho)$.

During the selection stage, starting from the root $\rho_t$, the proposer supplies a prior $p_\rho(a)\propto P_\theta(a\mid s_t,\lambda,\rho)$, which is the next-action distribution conditioned on $s_t$, $\lambda$, and the already decoded prefix $\rho$, consistent with Eq.~\ref{eq:plan-proposal}. This prior is normalized over executable macro-actions $\mathcal{A}(\rho)\subseteq\mathcal{A}$ that do not exceed the remaining turn budget. At each nonterminal node $\rho$, PUCT selects
\begin{small}
\begin{equation}
a^*=\arg\max_{a\in\mathcal{A}(\rho)}
\left[
\widetilde{Q}_\eta(\rho,a)
+
c_{\mathrm{puct}}p_\rho(a)
\frac{\sqrt{1+N(\rho)}}{1+N([\rho;a])}
\right],
\label{eq:onvir-puct}
\end{equation}
\end{small}where $c_{\mathrm{puct}}$ controls exploration and $\widetilde{Q}_\eta(\rho,a)=Q_\eta([\rho;a])$ for an existing child in the tree, while $\widetilde{Q}_\eta(\rho,a)=Q_\eta(\rho)$ for an unexpanded action with zero visits. Selection stops at an unexpanded action or when the turn budget is exhausted. In the former case, we create a child $[\rho;a]$ and initialize its statistics to zero, while in the latter, no expansion is performed. 

From the resulting leaf $\rho$, the proposer samples a completion $\rho^+\sim P_\theta(\cdot\mid s_t,\lambda,\rho)$ until $\mathrm{EOS}$ or the remaining-budget boundary. The refiner then predicts the utility $\widehat{U}_r(s_t,[\rho;\rho^+];\lambda)$, which is backpropagated to every node $\rho'$ on the selected path $\mathcal{P}$: $N^{\mathrm{vir}}(\rho')\leftarrow N^{\mathrm{vir}}(\rho')+1$ and $W^{\mathrm{vir}}(\rho')\leftarrow W^{\mathrm{vir}}(\rho')+\widehat{U}_r(s_t,[\rho;\rho^+];\lambda)$. This virtual rollout requires no candidate-model invocations, tool execution, or simulated dialogue transitions. The sampled completion is used only for leaf evaluation and is not inserted into the tree, and real statistics remain unchanged during virtual search.

After $S_V$ simulations, OnVir samples the macro-action $a_t$ under $s_t$ as 
\begin{small}
\begin{equation}
\Pr(a_t=a\mid s_t,\lambda)=N^{\mathrm{vir}}([\rho_t;a])/\sum_{a'\in\mathcal{A}(\rho_t)}N^{\mathrm{vir}}([\rho_t;a']),
\end{equation}
\end{small}where only current virtual visit counts are used, following \citet{silver2016mastering}. If a completed trajectory in $D_q$ already records the same state--action pair $(s_t,a_t)$, we reuse its logged model outputs instead of invoking the model again. If the episode continues, search restarts at $s_{t+1}$ from an empty-prefix root, and previous virtual rollouts are discarded while only real statistics supported by completed trajectories are reused. Once the episode terminates or exhausts the turn budget, the trajectory is added to $D_q$.  Algorithm~ ~\ref{alg:prore} and \ref{alg:onvir} in the Appendix summarize all procedures above.

For final evaluation, we train all components of ProRe on the full collected dataset $\mathcal{D}^{(Q)}=\mathcal{D}_0\cup\bigcup_{i=1}^{Q}D_i$, where $Q$ is the number of online rounds. At inference, for each routing state $s_t$, ProRe samples $S_I$ future plans from the proposer and re-ranks them using the refiner, as described in Sec.~\ref{sec:prore}. The detailed training procedure is provided in Appendix~\ref{sec:app-training} due to page limitations.

\section{Experiments}
\label{sec:experiments}

\subsection{Experimental Setting}
\label{sec:experimental-setting}
\textbf{Benchmarks and LLM Pool.}
Following \citet{mtrouter}, we evaluate on three long-horizon benchmarks. \textsc{ScienceWorld} (SW) is a text-based environment where an agent executes procedural experiments via multi-step commands. \textsc{Humanity's Last Exam} (HLE) consists of challenging cross-domain questions that require multi-step reasoning and tool use, and agents may invoke a paid web search tool. \textsc{SWE-bench Verified} (SWE-V) requires resolving real GitHub issues within repository sandboxes. We set the maximum number of environment turns $L$ to 50 for SW and SWE-V, and 30 for HLE. We split each benchmark into training, validation, and test sets. The test set contains in-domain (ID) and out-of-domain (OOD) splits, where OOD domains are disjoint from training and ID test domains. We construct the LLM pool $\mathcal{M}$ from seven widely used models spanning diverse capabilities and cost tiers, including DeepSeek V4 Flash, DeepSeek V4 Pro, GPT-5.4, GPT-5.4 Mini, GPT-5.4 Nano, Gemini 3.1 Flash-Lite, and MiniMax M3. 

\textbf{Baselines.} We compare our method with heuristic methods, episode-level routers, and multi-turn routers. Heuristic methods include the cheapest, strongest, and adaptive single-model policies, each of which selects one LLM for the entire episode based on training-set results under cost, performance, or preference-adaptive criteria. Episode-level routers, including ColdStartRouter (Cold)~\citep{acl2026task}, GraphRouter~\citep{graphrouter}, IRT-Router~\citep{song2025irt}, and RouterDC~\citep{routerdc}, select one model from the initial query and keep it fixed. For multi-turn routing, MTRouter~\citep{mtrouter} trains an outcome regressor and does not model user preferences. We further adapt it to MTPref, which uses the same architecture but regresses preference-conditioned utility. SeqRouter~\citep{seqroute} is trained with offline Q-learning, and DialRouter~\citep{DialRouter} with imitation learning.

\textbf{Implementation Details.} All candidate LLMs are decoded at temperature $0$. Following MTRouter, we set the prompt-cache hit rate to $r=0$ unless otherwise specified. Following existing work~\citep{graphrouter,acl2026task}, we consider three preference settings for $\lambda=(\lambda_p,\lambda_c)$, namely cost $(0.2,0.8)$, balance $(0.5,0.5)$, and performance $(0.8,0.2)$. We use a frozen Qwen3-Embedding-0.6B encoder~\citep{qwen3embedding} as the text embedder. The maximum macro-action duration is $N=L/10$. For ProRe, the proposer samples $S_I=8$ complete plans and retains the most recent $L_h=8$ interaction turns. For OnVir, we use $Q=3$ rounds with $B=4$ real trajectories per instance per round, and $S_V=128$ virtual rollouts with $c_{\mathrm{puct}}=1.5$ and $\eta=0.5$ in fixed mode. We repeat the main experiments and primary ablations twice and report the mean. Episode-level and multi-turn baselines use the same training data as MTRouter, in which each of the seven LLMs is run for two full episodes per training instance, along with five additional random-switch trajectories that uniformly resample the model at each turn.

Additional details on the benchmarks, baselines, and implementation are provided in Appendix~\ref{sec:app-impl}.

\subsection{Main Results}
\label{sec:results}
\begin{table*}[t]
\centering
\caption{Normalized cost, performance, and utility on SW, HLE, and SWE-V. We report results across three preference settings: cost, balance, and performance. ID Sum and OOD Sum denote the utility sums across the three preference settings in the in-domain and out-of-domain evaluations, respectively, and Overall is their average. For each dataset, the best and second-best values of $U$ and sums are highlighted in \textbf{bold} and \underline{underline}, respectively.}
\label{tab:main-results}
\begin{adjustbox}{max width=\textwidth}
\scriptsize
\begin{tabular}{@{}lllccYccYccYZccYccYccYZZ@{}}
\toprule
\multirow{3}{*}{\textbf{Data}} & \multirow{3}{*}{\textbf{Group}} & \multirow{3}{*}{\textbf{Method}}
 & \multicolumn{10}{c}{\textbf{In-Domain}}
 & \multicolumn{10}{c}{\textbf{OOD}}
 & \multicolumn{1}{c}{\multirow[c]{3}{*}{\textbf{Overall} $\uparrow$}} \\
\cmidrule(lr){4-13}\cmidrule(lr){14-23}
 &  &  & \multicolumn{3}{c}{\textbf{Cost}}
 & \multicolumn{3}{c}{\textbf{Balance}}
 & \multicolumn{3}{c}{\textbf{Performance}}
 & \multicolumn{1}{c}{\multirow[c]{2}{*}{\textbf{Sum} $\uparrow$}}
 & \multicolumn{3}{c}{\textbf{Cost}}
 & \multicolumn{3}{c}{\textbf{Balance}}
 & \multicolumn{3}{c}{\textbf{Performance}}
 & \multicolumn{1}{c}{\multirow[c]{2}{*}{\textbf{Sum} $\uparrow$}} & \multicolumn{1}{c}{} \\
\cmidrule(lr){4-6}\cmidrule(lr){7-9}\cmidrule(lr){10-12}
\cmidrule(lr){14-16}\cmidrule(lr){17-19}\cmidrule(lr){20-22}
 &  &  & C$\downarrow$ & P$\uparrow$ & \multicolumn{1}{c}{U$\uparrow$}
 & C$\downarrow$ & P$\uparrow$ & \multicolumn{1}{c}{U$\uparrow$}
 & C$\downarrow$ & P$\uparrow$ & \multicolumn{1}{c}{U$\uparrow$} & \multicolumn{1}{c}{}
 & C$\downarrow$ & P$\uparrow$ & \multicolumn{1}{c}{U$\uparrow$}
 & C$\downarrow$ & P$\uparrow$ & \multicolumn{1}{c}{U$\uparrow$}
 & C$\downarrow$ & P$\uparrow$ & \multicolumn{1}{c}{U$\uparrow$} & \multicolumn{1}{c}{} & \multicolumn{1}{c}{} \\
\midrule
\multirow{12}{*}{\rotatebox{90}{\textbf{SW}}} & \multirow{3}{*}{Heuristic} & Cheapest & 0.33 & 0.50 & -0.17 & 0.33 & 0.50 & 0.08 & 0.33 & 0.50 & 0.33 & 0.24 & 0.32 & 0.46 & \underline{-0.16} & 0.32 & 0.46 & \underline{0.07} & 0.32 & 0.46 & 0.30 & 0.21 & 0.23 \\
 &  & Strongest & 0.44 & 0.63 & -0.22 & 0.44 & 0.63 & 0.09 & 0.44 & 0.63 & 0.41 & 0.28 & 0.45 & 0.45 & -0.27 & 0.45 & 0.45 & 0.00 & 0.45 & 0.45 & 0.27 & 0.00 & 0.14 \\
 &  & Adaptive & 0.33 & 0.50 & -0.17 & 0.44 & 0.63 & 0.09 & 0.44 & 0.63 & 0.41 & 0.33 & 0.32 & 0.46 & \underline{-0.16} & 0.45 & 0.45 & 0.00 & 0.45 & 0.45 & 0.27 & 0.11 & 0.22 \\
\cmidrule{2-24}
 & \multirow{4}{*}{\shortstack{Episode-\\level}} & ColdStart & 0.33 & 0.55 & \underline{-0.15} & 0.32 & 0.55 & \underline{0.12} & 0.32 & 0.55 & 0.38 & 0.35 & 0.34 & 0.43 & -0.19 & 0.34 & 0.43 & 0.04 & 0.35 & 0.43 & 0.27 & 0.12 & \underline{0.24} \\
 &  & GraphRouter & 0.33 & 0.50 & -0.17 & 0.33 & 0.50 & 0.08 & 0.33 & 0.50 & 0.33 & 0.24 & 0.32 & 0.46 & \underline{-0.16} & 0.32 & 0.46 & \underline{0.07} & 0.32 & 0.46 & 0.30 & 0.21 & 0.23 \\
 &  & IRT-Router & 0.33 & 0.55 & \underline{-0.15} & 0.33 & 0.53 & 0.10 & 0.33 & 0.55 & 0.37 & 0.32 & 0.33 & 0.46 & -0.17 & 0.34 & 0.43 & 0.04 & 0.35 & 0.43 & 0.27 & 0.14 & 0.23 \\
 &  & RouterDC & 0.40 & 0.65 & -0.19 & 0.42 & 0.59 & 0.09 & 0.45 & 0.61 & 0.40 & 0.30 & 0.39 & 0.47 & -0.22 & 0.43 & 0.46 & 0.02 & 0.48 & 0.41 & 0.23 & 0.03 & 0.17 \\
\cmidrule{2-24}
 & \multirow{5}{*}{\shortstack{Multi-\\turn}} & MTRouter & 0.53 & 0.70 & -0.28 & 0.53 & 0.70 & 0.09 & 0.53 & 0.70 & \underline{0.45} & 0.26 & 0.57 & 0.55 & -0.35 & 0.57 & 0.55 & -0.01 & 0.57 & 0.55 & \underline{0.32} & -0.04 & 0.11 \\
 &  & MTPref & 0.38 & 0.63 & -0.18 & 0.39 & 0.59 & 0.10 & 0.40 & 0.63 & 0.42 & 0.34 & 0.38 & 0.49 & -0.21 & 0.44 & 0.49 & 0.02 & 0.44 & 0.51 & \underline{0.32} & 0.13 & \underline{0.24} \\
 &  & SeqRouter & 0.41 & 0.43 & -0.24 & 0.42 & 0.58 & 0.08 & 0.49 & 0.57 & 0.36 & 0.20 & 0.44 & 0.40 & -0.28 & 0.44 & 0.52 & 0.04 & 0.51 & 0.46 & 0.27 & 0.03 & 0.12 \\
 &  & DialRouter & 0.45 & 0.58 & -0.24 & 0.43 & 0.55 & 0.06 & 0.42 & 0.63 & 0.42 & 0.24 & 0.43 & 0.46 & -0.25 & 0.43 & 0.51 & 0.04 & 0.42 & 0.50 & \underline{0.32} & 0.11 & 0.18 \\
\cmidrule{3-24}
 &  & \textbf{Ours} & 0.31 & 0.63 & \textbf{-0.12} & 0.35 & 0.66 & \textbf{0.16} & 0.36 & 0.71 & \textbf{0.50} & \textbf{0.54} & 0.34 & 0.60 & \textbf{-0.15} & 0.35 & 0.55 & \textbf{0.10} & 0.38 & 0.57 & \textbf{0.38} & \textbf{0.33} & \textbf{0.44} \\
\midrule
\multirow{12}{*}{\rotatebox{90}{\textbf{HLE}}} & \multirow{3}{*}{Heuristic} & Cheapest & 0.62 & 0.18 & -0.46 & 0.62 & 0.18 & -0.22 & 0.62 & 0.18 & 0.02 & -0.66 & 0.60 & 0.20 & -0.44 & 0.60 & 0.20 & -0.20 & 0.60 & 0.20 & 0.04 & -0.60 & -0.63 \\
 &  & Strongest & 0.69 & 0.30 & -0.50 & 0.69 & 0.30 & \underline{-0.20} & 0.69 & 0.30 & \textbf{0.10} & -0.60 & 0.72 & 0.37 & -0.50 & 0.72 & 0.37 & \underline{-0.18} & 0.72 & 0.37 & \underline{0.15} & -0.53 & -0.57 \\
 &  & Adaptive & 0.62 & 0.18 & -0.46 & 0.62 & 0.18 & -0.22 & 0.69 & 0.30 & \textbf{0.10} & -0.58 & 0.60 & 0.20 & -0.44 & 0.60 & 0.20 & -0.20 & 0.72 & 0.37 & \underline{0.15} & \underline{-0.49} & -0.54 \\
\cmidrule{2-24}
 & \multirow{4}{*}{\shortstack{Episode-\\level}} & ColdStart & 0.49 & 0.08 & -0.38 & 0.52 & 0.09 & -0.22 & 0.53 & 0.10 & -0.03 & -0.63 & 0.56 & 0.09 & -0.43 & 0.61 & 0.16 & -0.22 & 0.59 & 0.14 & -0.01 & -0.66 & -0.65 \\
 &  & GraphRouter & 0.47 & 0.05 & -0.37 & 0.47 & 0.05 & -0.21 & 0.47 & 0.05 & -0.06 & -0.64 & 0.51 & 0.03 & \underline{-0.40} & 0.51 & 0.03 & -0.24 & 0.51 & 0.03 & -0.07 & -0.71 & -0.68 \\
 &  & IRT-Router & 0.47 & 0.06 & \underline{-0.36} & 0.55 & 0.15 & \underline{-0.20} & 0.62 & 0.23 & \underline{0.06} & \underline{-0.50} & 0.52 & 0.07 & \underline{-0.40} & 0.58 & 0.18 & -0.20 & 0.66 & 0.29 & 0.10 & -0.50 & \underline{-0.50} \\
 &  & RouterDC & 0.51 & 0.10 & -0.39 & 0.52 & 0.11 & -0.21 & 0.52 & 0.10 & -0.02 & -0.62 & 0.61 & 0.14 & -0.46 & 0.62 & 0.17 & -0.23 & 0.63 & 0.13 & -0.02 & -0.71 & -0.67 \\
\cmidrule{2-24}
 & \multirow{5}{*}{\shortstack{Multi-\\turn}} & MTRouter & 0.63 & 0.16 & -0.47 & 0.63 & 0.16 & -0.23 & 0.63 & 0.16 & 0.00 & -0.70 & 0.64 & 0.21 & -0.47 & 0.64 & 0.21 & -0.22 & 0.64 & 0.21 & 0.04 & -0.65 & -0.68 \\
 &  & MTPref & 0.47 & 0.08 & \underline{-0.36} & 0.55 & 0.14 & \underline{-0.20} & 0.59 & 0.17 & 0.02 & -0.54 & 0.52 & 0.10 & \underline{-0.40} & 0.59 & 0.17 & -0.21 & 0.61 & 0.17 & 0.01 & -0.60 & -0.57 \\
 &  & SeqRouter & 0.60 & 0.19 & -0.45 & 0.64 & 0.16 & -0.24 & 0.64 & 0.13 & -0.02 & -0.71 & 0.64 & 0.29 & -0.46 & 0.70 & 0.35 & \underline{-0.18} & 0.65 & 0.16 & 0.00 & -0.64 & -0.68 \\
 &  & DialRouter & 0.54 & 0.11 & -0.41 & 0.53 & 0.12 & \underline{-0.20} & 0.52 & 0.08 & -0.04 & -0.65 & 0.56 & 0.20 & -0.41 & 0.60 & 0.19 & -0.21 & 0.58 & 0.14 & 0.00 & -0.62 & -0.64 \\
\cmidrule{3-24}
 &  & \textbf{Ours} & 0.33 & 0.08 & \textbf{-0.25} & 0.47 & 0.14 & \textbf{-0.17} & 0.64 & 0.29 & \textbf{0.10} & \textbf{-0.32} & 0.44 & 0.08 & \textbf{-0.33} & 0.57 & 0.22 & \textbf{-0.17} & 0.70 & 0.41 & \textbf{0.19} & \textbf{-0.31} & \textbf{-0.32} \\
\midrule
\multirow{12}{*}{\rotatebox{90}{\textbf{SWE-V}}} & \multirow{3}{*}{Heuristic} & Cheapest & 0.44 & 0.52 & \underline{-0.24} & 0.44 & 0.52 & \underline{0.04} & 0.44 & 0.52 & 0.33 & 0.13 & 0.47 & 0.46 & \underline{-0.28} & 0.47 & 0.46 & -0.01 & 0.47 & 0.46 & 0.27 & -0.02 & 0.06 \\
 &  & Strongest & 0.65 & 0.62 & -0.40 & 0.65 & 0.62 & -0.02 & 0.65 & 0.62 & 0.37 & -0.05 & 0.67 & 0.61 & -0.41 & 0.67 & 0.61 & -0.03 & 0.67 & 0.61 & 0.35 & -0.09 & -0.07 \\
 &  & Adaptive & 0.44 & 0.52 & \underline{-0.24} & 0.44 & 0.52 & \underline{0.04} & 0.65 & 0.62 & 0.37 & \underline{0.17} & 0.47 & 0.46 & \underline{-0.28} & 0.47 & 0.46 & -0.01 & 0.67 & 0.61 & 0.35 & 0.06 & \underline{0.12} \\
\cmidrule{2-24}
 & \multirow{4}{*}{\shortstack{Episode-\\level}} & ColdStart & 0.44 & 0.52 & \underline{-0.24} & 0.44 & 0.52 & \underline{0.04} & 0.44 & 0.52 & 0.33 & 0.13 & 0.47 & 0.46 & \underline{-0.28} & 0.47 & 0.46 & -0.01 & 0.47 & 0.46 & 0.27 & -0.02 & 0.06 \\
 &  & GraphRouter & 0.44 & 0.52 & \underline{-0.24} & 0.44 & 0.52 & \underline{0.04} & 0.44 & 0.52 & 0.33 & 0.13 & 0.47 & 0.46 & \underline{-0.28} & 0.47 & 0.46 & -0.01 & 0.47 & 0.46 & 0.27 & -0.02 & 0.06 \\
 &  & IRT-Router & 0.44 & 0.52 & \underline{-0.24} & 0.44 & 0.52 & \underline{0.04} & 0.44 & 0.52 & 0.33 & 0.13 & 0.47 & 0.46 & \underline{-0.28} & 0.47 & 0.46 & -0.01 & 0.47 & 0.46 & 0.27 & -0.02 & 0.06 \\
 &  & RouterDC & 0.48 & 0.48 & -0.29 & 0.51 & 0.54 & 0.01 & 0.52 & 0.56 & 0.34 & 0.06 & 0.51 & 0.45 & -0.32 & 0.55 & 0.47 & -0.04 & 0.56 & 0.49 & 0.28 & -0.08 & -0.01 \\
\cmidrule{2-24}
 & \multirow{5}{*}{\shortstack{Multi-\\turn}} & MTRouter & 0.60 & 0.62 & -0.35 & 0.60 & 0.62 & 0.01 & 0.60 & 0.62 & \underline{0.38} & 0.04 & 0.67 & 0.56 & -0.42 & 0.67 & 0.56 & -0.05 & 0.67 & 0.56 & 0.31 & -0.16 & -0.06 \\
 &  & MTPref & 0.41 & 0.43 & \underline{-0.24} & 0.49 & 0.50 & 0.01 & 0.58 & 0.54 & 0.32 & 0.09 & 0.46 & 0.37 & -0.29 & 0.61 & 0.53 & -0.04 & 0.63 & 0.55 & 0.31 & -0.02 & 0.04 \\
 &  & SeqRouter & 0.63 & 0.34 & -0.43 & 0.63 & 0.43 & -0.10 & 0.55 & 0.47 & 0.27 & -0.26 & 0.63 & 0.24 & -0.46 & 0.64 & 0.32 & -0.16 & 0.58 & 0.53 & 0.31 & -0.31 & -0.29 \\
 &  & DialRouter & 0.56 & 0.56 & -0.34 & 0.55 & 0.46 & -0.04 & 0.54 & 0.52 & 0.31 & -0.07 & 0.56 & 0.63 & -0.32 & 0.56 & 0.67 & \underline{0.05} & 0.56 & 0.63 & \underline{0.39} & \underline{0.12} & 0.03 \\
\cmidrule{3-24}
 &  & \textbf{Ours} & 0.43 & 0.59 & \textbf{-0.23} & 0.47 & 0.60 & \textbf{0.06} & 0.50 & 0.65 & \textbf{0.42} & \textbf{0.25} & 0.51 & 0.66 & \textbf{-0.27} & 0.51 & 0.64 & \textbf{0.07} & 0.60 & 0.66 & \textbf{0.41} & \textbf{0.21} & \textbf{0.23} \\
\bottomrule
\end{tabular}
\end{adjustbox}
\vspace{-10pt}
\end{table*}
\textbf{Effectiveness of Our Method.}
We evaluate ProRe, trained on OnVir-collected trajectories, against heuristic, episode-level, and multi-turn routers trained on MTRouter data. Table~\ref{tab:main-results} presents the comparison, and the results reveal three findings. (1) ProRe achieves the highest utility across all benchmarks and preference settings, exceeding the best competing method by $0.20$, $0.18$, and $0.11$ in Overall on SW, HLE, and SWE-V, respectively. It also responds smoothly to preferences. As the performance weight increases from $0.2$ to $0.8$, both cost and performance increase on the in-domain split (e.g., on SW, the cost--performance pair shifts from $(0.31, 0.63)$ to $(0.36, 0.71)$), whereas several episode-level routers remain close to a fixed single-model policy. (2) Multi-turn routing alone does not necessarily outperform heuristic or episode-level routing. On SWE-V, the best multi-turn router, MTPref, achieves an Overall of $0.04$, below the Adaptive router's $0.12$. This suggests that implicit future modeling via imitation learning or Q-learning may be insufficient for long-horizon routing, especially with Q-learning, where bootstrapping can propagate value-estimation errors. (3) ProRe also generalizes better to out-of-domain tasks and remains best in each benchmark in OOD settings, though a gap between in-domain and out-of-domain performance persists. It highlights cross-task-family generalization as an open challenge for multi-turn routing.
\begin{figure*}[t]
\centering
\begin{minipage}[t]{0.63\linewidth}
\centering
\vspace{0pt}
\includegraphics[width=\linewidth]{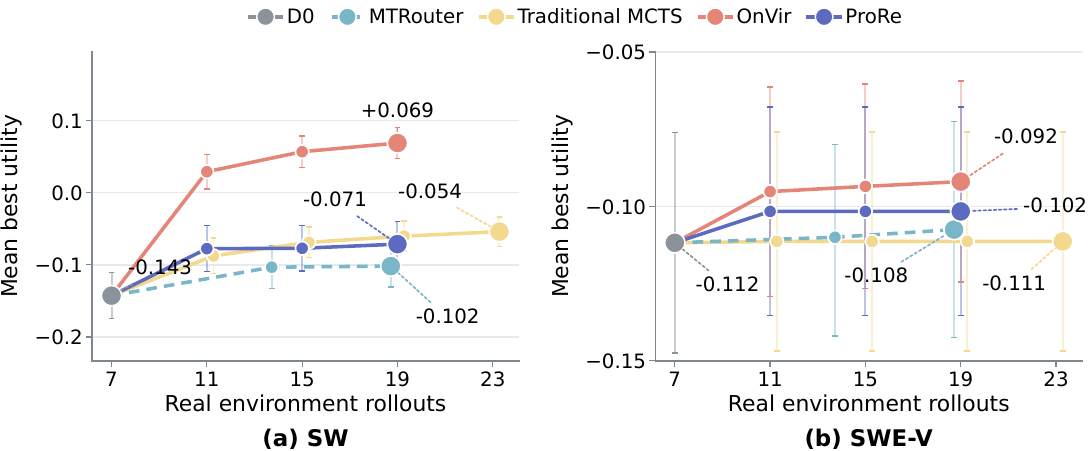}
\caption{Mean best per-task utility versus the number of real-environment rollouts under the cost preference, across 50 training examples. Within each benchmark, all collection strategies start from the same $\mathcal{D}_0$. Vertical bars show 95\% Wald confidence intervals. Markers are slightly offset along the $x$-axis to avoid overlap.}
\label{fig:collection-method}
\end{minipage}\hfill
\begin{minipage}[t]{0.34\linewidth}
\centering
\vspace{0pt}
\includegraphics[width=\linewidth]{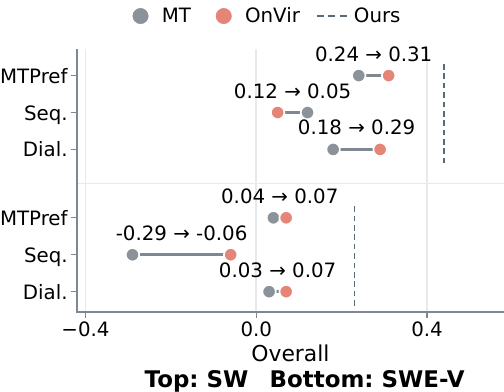}
\caption{Overall of multi-turn routers trained on MTRouter data (MT) and OnVir data (OnVir). The dashed line is the performance of our method.}
\label{fig:onvir-overall}
\end{minipage}
\vspace{-15pt}
\end{figure*}

\textbf{Effectiveness of OnVir.}
We assess whether OnVir collects higher-quality training data through two experiments. First, we compare the best trajectory utility obtained by OnVir, ProRe, traditional MCTS, and the MTRouter strategy under comparable interaction budgets. All strategies start from the same seven-trajectory bootstrap set $\mathcal{D}_0$ in each benchmark. Here ProRe collects the same twelve real trajectories as OnVir but omits the search tree, drawing each trajectory independently from the proposer. Fig.~\ref{fig:collection-method} shows that OnVir achieves the highest mean best-trajectory utility on both SW and SWE-V with substantially fewer real trajectories. This indicates that virtual rollouts provide more informative search signals, whereas ProRe collapses toward a static utility due to the lack of exploration, confirming the role of MCTS.  Second, we train MTPref, SeqRouter, and DialRouter on OnVir-collected data and compare them with the same methods trained on MTRouter data. Fig.~\ref{fig:onvir-overall} shows their overall utility on SW and SWE-V, while Table~\ref{tab:onvir-baselines} reports the per-preference utilities. The results show that OnVir data consistently improves overall utility, with SeqRouter on SW as the only exception, consistent with the instability of offline Q-learning in long-horizon routing, where value estimation collapses toward a cheap model due to bootstrapping errors. Overall, OnVir improves trajectory quality and provides useful supervision for downstream router learning.


\subsection{Ablation Studies}
\label{sec:ablation-studies}
\textbf{Ablation of the Design of ProRe.}
Table~\ref{tab:prore-design-ablation} reports the mean utility over SW and SWE-V for each preference of various variants of ProRe. Per-benchmark results are given in Table~\ref{tab:prore-design-ablation-full}. The results suggest the following: (1) Removing the macro-action design by setting the action duration to $N=1$ does not substantially affect routing performance, demonstrating that its main role is to reduce the number of routing decisions. (2) Removing the refiner by letting the proposer greedily execute the highest-probability macro-action at each state, or removing the proposer by replacing its sampled plans with a single-model plan per LLM that remains fixed until EOS, both cause a substantial drop. This verifies the necessity of both components, where the refiner supplies a corrective signal, and the proposer supplies high-quality candidate routing plans. (3) Removing the future-plan condition $\rho_t^{+}$ from the refiner and conditioning only on the current state $s_t$ lowers utility. This shows that incorporating explicit future information is important for cost and performance estimation, and that implicit future modeling is insufficient.
\begin{table*}[t]
\centering
\begin{minipage}[t]{0.58\linewidth}
\centering
\vspace{0pt}
\caption{Mean utility of ProRe variants across SW and SWE-V. Each preference is the average of SW and SWE-V. Sum is the sum of the three preferences in that row, and Overall averages the two sums. Best values are in \textbf{bold}.}
\label{tab:prore-design-ablation}
\begin{adjustbox}{max width=\linewidth}
\scriptsize
\begin{tabular}{@{}lccccccccc@{}}
\toprule
\multirow{2}{*}{\textbf{Variant}}
 & \multicolumn{4}{c}{\textbf{In-Domain}}
 & \multicolumn{4}{c}{\textbf{OOD}}
 & \multicolumn{1}{c}{\multirow[c]{2}{*}{\textbf{Overall} $\uparrow$}} \\
\cmidrule(lr){2-5}\cmidrule(lr){6-9}
 & \textbf{Cost} & \textbf{Bal.} & \textbf{Perf.} & \textbf{Sum}
 & \textbf{Cost} & \textbf{Bal.} & \textbf{Perf.} & \textbf{Sum} & \\
\midrule
Ours & -0.18 & 0.11 & \textbf{0.46} & 0.39 & \textbf{-0.21} & \textbf{0.09} & \textbf{0.40} & \textbf{0.28} & \textbf{0.34} \\
w/o Macro-action & \textbf{-0.15} & \textbf{0.15} & \textbf{0.46} & \textbf{0.46} & -0.22 & 0.08 & 0.34 & 0.20 & 0.33 \\
w/o Refiner & -0.20 & 0.07 & 0.43 & 0.30 & -0.23 & 0.07 & 0.35 & 0.19 & 0.25 \\
w/o Proposer & -0.17 & 0.10 & 0.45 & 0.38 & -0.31 & 0.05 & 0.38 & 0.12 & 0.25 \\
w/o Plan Condition & -0.21 & 0.14 & 0.44 & 0.37 & -0.22 & 0.08 & 0.36 & 0.22 & 0.30 \\
\bottomrule
\end{tabular}
\end{adjustbox}
\end{minipage}\hfill
\begin{minipage}[t]{0.40\linewidth}
\centering
\vspace{0pt}
\caption{Mean in-domain utility of cache-rate variants across SW and SWE-V. Sum is the sum of the three preferences in that block. Best values in each column are in \textbf{bold}.}
\label{tab:cache-rate}
\begin{adjustbox}{max width=\linewidth}
\scriptsize
\begin{tabular}{@{}lcccccccc@{}}
\toprule
\multirow{2}{*}{\textbf{Method}}
 & \multicolumn{4}{c}{$r{=}1.0$}
 & \multicolumn{4}{c}{$r{=}0.5$} \\
\cmidrule(lr){2-5}\cmidrule(lr){6-9}
 & \textbf{Cost} & \textbf{Bal.} & \textbf{Perf.} & \textbf{Sum}
 & \textbf{Cost} & \textbf{Bal.} & \textbf{Perf.} & \textbf{Sum} \\
\midrule
Repricing & \textbf{-0.08} & 0.16 & 0.46 & 0.54 & \textbf{-0.12} & 0.12 & 0.44 & 0.44 \\
Retrain & \textbf{-0.08} & \textbf{0.18} & 0.46 & \textbf{0.56} & -0.14 & \textbf{0.14} & \textbf{0.47} & \textbf{0.47} \\
w/o Proposer & -0.12 & \textbf{0.18} & 0.44 & 0.50 & -0.17 & 0.10 & 0.43 & 0.36 \\
MTPref & -0.11 & \textbf{0.18} & \textbf{0.47} & 0.54 & -0.15 & 0.12 & 0.41 & 0.38 \\
Adaptive & -0.10 & 0.14 & 0.44 & 0.48 & -0.16 & 0.09 & 0.42 & 0.35 \\
\bottomrule
\end{tabular}
\end{adjustbox}
\end{minipage}
\vspace{-10pt}
\end{table*}

\textbf{Cache-Rate Compatibility.}
We design the refiner's cost estimator to predict per-turn input and output token counts rather than monetary cost, so the same predictions can be repriced under different prompt-cache hit rates $r$. We vary $r\in\{0.5,1.0\}$ and report mean in-domain utility on SW and SWE-V in Table~\ref{tab:cache-rate}, with per-benchmark results in Table~\ref{tab:cache-rate-full}. We compare four variants: Repricing uses the proposer trained at $r{=}0$ and prices token predictions at the target $r$ during refiner ranking; Retrain relabels OnVir trajectories collected at $r{=}0$ and retrains the proposer, whereas MTPref relabels MTRouter data and is retrained for each $r$; w/o Proposer is the heuristic variant from the ablation above; Adaptive selects one LLM for the entire episode based on training-set results under target $r$.
Retrain achieves the highest summed utility, while Repricing remains competitive without retraining, outperforms MTPref at $r{=}0.5$ and shows clear advantages over Adaptive. This shows that predicting token counts rather than monetary cost can effectively mitigate cache-rate variations. However, the gap between Repricing and MTPref vanishes at $r{=}1.0$, as expected, since OnVir data were collected at $r{=}0$ and relabeling cannot fully bridge the behavior--expert gap. These results highlight the importance of both data quality and stable cache rates for reliable downstream routing.

\begin{wrapfigure}{r}{0.5\textwidth}
\centering
\vspace{-8pt}
\includegraphics[width=\linewidth]{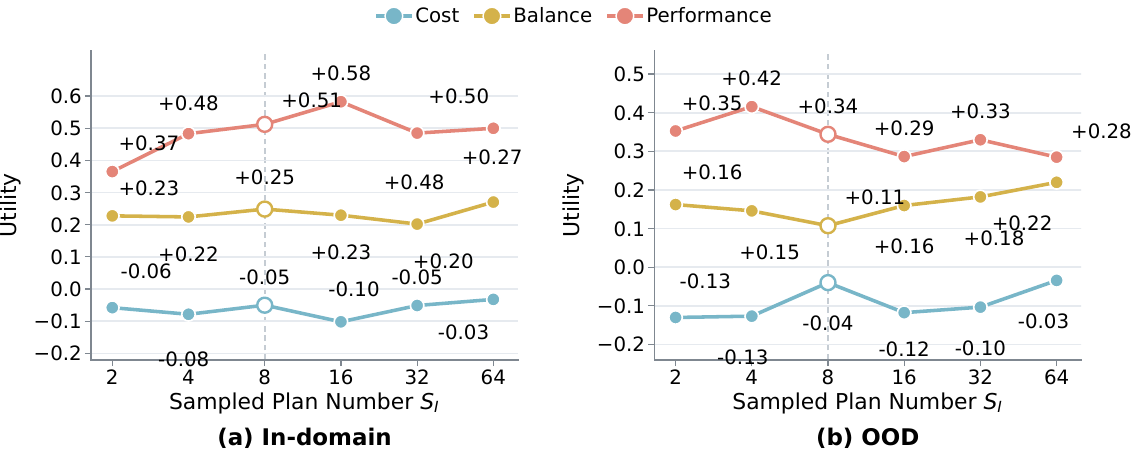}
\caption{Utility versus the number of sampled plans $S_I$ for subsequent plan refinement on SW.}
\label{fig:sample-refine-s}
\vspace{-8pt}
\end{wrapfigure}

\textbf{Number of Sampled Plans.}
We evaluate the effect of the number of sampled plans $S_I$ from the proposer of ProRe in Fig.~\ref{fig:sample-refine-s}, using a 30-example subset of SW to reduce cost. The results show that utility is mainly sensitive to $S_I$ under the performance preference, with in-domain utility peaking at $S_I=16$ and OOD utility peaking earlier at $S_I=4$. Balance and cost utilities also fluctuate across $S_I$, and a larger $S_I$ does not yield consistent gains. These non-monotonic results suggest diminishing returns and potential noise from larger $S_I$, while the moderate default $S_I=8$ remains reasonable.

\section{Conclusion}
\label{sec:conclusion}
Learning effective multi-turn routers poses two key challenges. First, estimating long-horizon action values that depend on subsequent routing plans is difficult. Second, acquiring high-quality supervision under a limited sampling budget is intractable, as costly rollouts and exponential search space hinder coverage. We address these challenges with ProRe, which samples complete future routing plans with variable-duration macro-actions and uses a plan-conditioned refiner to estimate terminal performance and cumulative cost before executing the first macro-action. We further introduce OnVir, which augments MCTS with virtual rollouts in which the proposer completes search prefixes and the refiner evaluates them to provide search signals, thereby avoiding costly real-environment rollouts. Across three long-horizon benchmarks and different user preferences, ProRe outperforms existing methods in routing performance and performance--cost trade-offs, while OnVir obtains higher-quality training trajectories under comparable budgets.

\subsection*{AI use statement}
In this work, we used generative AI tools to implement and debug the proposed method and the experimental pipeline, and to check the proofs. We have not used generative AI tools to help develop theoretical models or conceptual frameworks, formulate mathematical claims, provide critical ingredients for proving mathematical claims, assist in the writing of proofs, propose or refine hypotheses, design or provide feedback on research methodology, generate synthetic data, assist with translation, support qualitative and thematic data analysis, or interpret results. Cleaning and reformatting datasets is not applicable to this work. Additionally, we used generative AI tools to create and edit the manuscript to improve readability. The remaining recommended disclosure tasks were not used or are not applicable.

We have reviewed all AI-assisted work. Code produced with AI assistance was inspected and tested by the authors. All AI-polished text was checked by the authors for factual accuracy and originality. Experimental code and results produced with AI assistance were reviewed by the authors. We take responsibility for the final content of this work, including text, claims, and artifacts produced with the aid of generative AI.

\subsection*{Ethics statement}
This work does not raise ethical concerns. It does not involve human subjects, personal data, or other issues covered by the Code of Ethics.

\subsection*{Reproducibility statement}
The code and data will be released after the paper is accepted. To help reproducibility, we provide detailed algorithms and experimental settings in the Appendix.



\bibliography{iclr2027_conference}
\bibliographystyle{iclr2027_conference}

\appendix
\newpage
\section*{Appendix Overview}
\noindent
The appendix is organized as follows: Appendix~\ref{sec:app-method} provides further details of the proposed method. It describes the proposer and refiner architectures (Appendix~\ref{sec:app-implementationProRe}), the training procedure for online updates and final evaluation (Appendix~\ref{sec:app-training}), and the inference and collection algorithms for ProRe and OnVir (Appendix~\ref{sec:app-algorithms}).

Appendix~\ref{sec:app-setup} reports the experimental setup. It describes the benchmarks, data splits, and the LLM pool with pricing (Appendix~\ref{sec:app-dataset}), the episode-level and multi-turn baselines (Appendix~\ref{sec:app-baselines}), the training and inference configurations (Appendix~\ref{sec:app-impl}), and trajectory replay during OnVir collection (Appendix~\ref{sec:app-replay}).

Appendix~\ref{sec:app-results} presents additional experimental results, including supplementary ablations of the ProRe design and of training-data sources, the main comparison repriced at provider-billed cache costs, the effects of the collection search budget, the mixing coefficient, and online learning, and a comparison of the learned performance head with pretrained reward models.

Appendix~\ref{sec:app-limitation} discusses the limitations of the present study and directions for future work, including scaling the training data and the router, and integrating separately trained preferences into a single model.
\section{Details of Method}
\label{sec:app-method}
\subsection{Implementation of ProRe}
\label{sec:app-implementationProRe}
\paragraph{Proposer details.}
The proposer generates a future routing plan in an autoregressive manner. At decoding step $j$, let $\boldsymbol{\rho}_{t:j-1}^{+}=(\mathbf{a}_t,\ldots,\mathbf{a}_{j-1})$ denote the token embeddings of the already generated action prefix $(a_t,\ldots,a_{j-1})$. These embeddings are constructed as in Eq.~\ref{eq:action-embedding} but without the usage term, since the corresponding macro-actions have not yet been executed. We prepend a learned $\mathrm{BOS}$ token and add positional information, obtaining the prefix embeddings $\mathbf{Y}_{t,j}=[\mathbf{e}_{\mathrm{BOS}};\boldsymbol{\rho}_{t:j-1}^{+}]$. The decoder then conditions on $\mathbf{Y}_{t,j}$ and the state information $\mathbf{H}_t$ to produce a hidden state $\mathbf{z}_j$, which summarizes the generated prefix and the conditioning context and is used to predict the next macro-action $a_j$. For clarity, we illustrate the computation using a single decoder layer:
\begin{equation}
\mathbf{z}_j
=
\operatorname{MHA}\!\left(
\mathbf{Q}=\operatorname{MHA}_{\mathrm{causal}}(\mathbf{Q}=\mathbf{Y}_{t,j},\,\mathbf{K}=\mathbf{Y}_{t,j},\,\mathbf{V}=\mathbf{Y}_{t,j}),
\,\mathbf{K}=\mathbf{H}_t,
\,\mathbf{V}=\mathbf{H}_t
\right)_{\mathrm{last}},
\end{equation}
where $\operatorname{MHA}$ denotes multi-head attention, and $\mathbf{Q}$, $\mathbf{K}$, and $\mathbf{V}$ specify its query, key, and value inputs. The inner $\operatorname{MHA}_{\mathrm{causal}}$ applies causal self-attention over the prefix embeddings, and the outer $\operatorname{MHA}$ applies cross-attention to $\mathbf{H}_t$. The subscript $\mathrm{last}$ selects the representation of the final prefix token, yielding the decoder hidden state $\mathbf{z}_j$. Projections, residual connections, layer normalization, and feed-forward blocks are omitted for brevity.

Given $\mathbf{z}_j$, two linear softmax heads produce distributions over the model vocabulary $\mathcal{V}_m$ and the duration vocabulary $\mathcal{V}_n$, respectively. For a macro-action $(m,n)$,
\begin{equation}
P_\theta(a_j=(m,n)\mid s_t,\lambda,a_{t:j-1})
=
P_\theta^m(m\mid\mathbf{z}_j)
P_\theta^n(n\mid\mathbf{z}_j).
\end{equation}
The termination probability is $P_\theta^m(\mathrm{EOS}\mid\mathbf{z}_j)$, and the duration head is ignored when $\mathrm{EOS}$ is selected. The $\mathrm{BOS}$ token initializes autoregressive decoding but is never predicted. 

\paragraph{Refiner details.}
The refiner comprises a performance predictor $V_\phi$ and a cost predictor $C_\psi$. For clarity, we similarly illustrate the computation using a single Transformer layer and omit other layers, residual connections, layer normalization, and feed-forward blocks. For a candidate future routing plan $\rho_{t,i}^{+}\in\mathcal{P}_t$, the performance predictor first forms $\mathbf{X}_{t,i}=[\mathbf{e}_{\mathrm{CLS}};\mathbf{H}_t;\boldsymbol{\rho}_{t,i}^{+}]$, where $\mathbf{e}_{\mathrm{CLS}}$ is a learned token, $\mathbf{H}_t$ is the conditioning information, and $\boldsymbol{\rho}_{t,i}^{+}$ denotes the embeddings of the candidate plan. A self-attention Transformer encoder then computes: 
\begin{equation}
    \mathbf{v}_{t,i}=\operatorname{MHA}(\mathbf{Q}=\mathbf{X}_{t,i},\,\mathbf{K}=\mathbf{X}_{t,i},\,\mathbf{V}=\mathbf{X}_{t,i})[0],
\end{equation} where $[0]$ selects the $\mathrm{CLS}$ representation. A two-layer MLP with GELU activation maps $\mathbf{v}_{t,i}$ to a normalized terminal-performance estimate $\hat{R}_{t,i}$, which is clipped to $[0,1]$ during ranking.

For cost prediction, $C_\psi$ first expands each macro-action $(m,n)$ into $n$ unit-duration actions $(m,1)$, yielding an expanded plan $\widehat{\rho}_{t,i}^{+}$ of length $L_{t,i}=\sum_{j=t}^{T_{t,i}-1}n_j$, where $T_{t,i}$ is the number of macro-actions in $\rho_{t,i}^{+}$. Let $\widehat{\boldsymbol{\rho}}_{t,i}^{+}$ denote the embeddings of the expanded plan with positional information, and let $\tilde{m}_{t,i,\ell}$ denote the model assigned to future turn $\ell$. The cost encoder takes $\mathbf{X}_{t,i}^{C}=[\mathbf{e}_{\mathrm{CLS}};\mathbf{H}_t;\widehat{\boldsymbol{\rho}}_{t,i}^{+}]$ as input and computes 
\begin{equation}
    \mathbf{C}_{t,i}=\operatorname{MHA}(\mathbf{Q}=\mathbf{X}_{t,i}^{C},\,\mathbf{K}=\mathbf{X}_{t,i}^{C},\,\mathbf{V}=\mathbf{X}_{t,i}^{C})_{\mathrm{future}},
\end{equation}
where the subscript $\mathrm{future}$ retains only the representations of the expanded future plan. For each future turn $\ell$, an MLP predicts log-transformed usage for input tokens, output tokens, and optional tool calls, yielding the nonnegative estimates $\hat{\mathbf{u}}_{t,i,\ell}=(\hat{u}^{\mathrm{in}}_{t,i,\ell},\hat{u}^{\mathrm{out}}_{t,i,\ell},\hat{u}^{\mathrm{tool}}_{t,i,\ell})=\max\{\exp(\operatorname{MLP}_{C}(\mathbf{C}_{t,i}[\ell]))-1,0\}$. Predicting usage before applying prices allows the refiner to evaluate under different cache-hit rates $r$. The predicted remaining cost is
\begin{equation}
\widehat{C}_{r}(s_t,\rho_{t,i}^{+})
=
\sum_{\ell=0}^{L_{t,i}-1}
\left(
\hat{u}^{\mathrm{in}}_{t,i,\ell} p_{\tilde{m}_{t,i,\ell}}^{\mathrm{in}}(r)
+
\hat{u}^{\mathrm{out}}_{t,i,\ell} p_{\tilde{m}_{t,i,\ell}}^{\mathrm{out}}
+
\hat{u}^{\mathrm{tool}}_{t,i,\ell} p^{\mathrm{tool}}
\right),
\end{equation}
where $p_m^{\mathrm{in}}(r)$, $p_m^{\mathrm{out}}$, and $p^{\mathrm{tool}}$ denote the effective input-token, output-token, and per-call tool prices of corresponding $m$. Finally, the predicted utility is $\widehat{U}_r(s_t,\rho_{t,i}^{+};\lambda)=\lambda_p \hat{R}_{t,i}-\lambda_c\operatorname{Norm}_C(C_r(\rho_t)+\widehat{C}_r(s_t,\rho_{t,i}^{+}))$, where $C_r(\rho_t)$ is the cost incurred by the executed routing history under cache-hit rate $r$. ProRe ranks candidate plans by $\widehat{U}_r$ and selects the highest-utility one.
\subsection{Details of Training}
\label{sec:app-training}
\paragraph{Data construction.}
For each routing decision at step $t$ in every completed trajectory $\tau \in \mathcal{D}^{(q)}$, we create a training example from the context $(s_t,\lambda,\rho_t)$, the observed future plan $\rho_t^+$, the normalized terminal performance $y=\operatorname{Norm}_R(R(\tau))$, where $R(\tau)$ is the terminal task performance of $\tau$, and per-turn usage for input tokens, output tokens, and optional tool calls. For cost-predictor training, we expand $\rho_t^+$ into unit-duration turns and record a usage vector $\mathbf{u}_{e,j}$ for each expanded turn $j$, with components for input-token, output-token, and tool-call usage if applicable (i.e., HLE benchmark).

\paragraph{Proposer training.}
For the proposer $P_\theta$, we group examples by routing context $(s_t,\lambda,\rho_t)$ and retain only groups containing at least two distinct observed future plans. From each retained group, we select the plan whose complete trajectory achieves the highest realized utility under $\lambda$, denoted by $\rho_t^{+,\star}$. Let $\mathcal{E}_{\mathrm{plan}}$ denote the resulting set of tuples $(s_t,\lambda,\rho_t,\rho_t^{+,\star})$. For each selected plan, let $\bar m_j\in\mathcal{V}_m$ denote the target model symbol or $\mathrm{EOS}$ at prediction step $j$, and let $\bar n_j\in\mathcal{V}_n$ denote the target duration when $\bar m_j\neq\mathrm{EOS}$. With the decoder state $\mathbf{z}_j$ obtained under teacher forcing on the gold prefix, the proposer is trained by minimizing
\begin{equation}
\mathcal{L}_{\mathrm{plan}}(\theta)
=
-\mathbb{E}_{(s_t,\lambda,\rho_t,\rho_t^{+,\star})\sim\mathcal{E}_{\mathrm{plan}}}
\sum_{j=0}^{J}
\left[
\log P_\theta^m(\bar m_j\mid\mathbf{z}_j)
+
\mathbf{1}[\bar m_j\neq\mathrm{EOS}]
\log P_\theta^n(\bar n_j\mid\mathbf{z}_j)
\right].
\label{eq:app-proposer-loss}
\end{equation}
\paragraph{Refiner training.}
For the refiner, each real routing decision yields an example $(s_t,\lambda,\rho_t,\rho_t^+,y,\{\mathbf{u}_{e,\ell}\}_\ell)$. Let $\mathcal{E}_{\mathrm{ref}}$ denote the set of such examples. The performance predictor $V_\phi$ and the cost predictor $C_\psi$ are trained independently. The performance predictor is trained by minimizing the squared error
\begin{equation}
\mathcal{L}_{\mathrm{perf}}(\phi)
=
\mathbb{E}_{(s_t,\lambda,\rho_t,\rho_t^+,y)\sim\mathcal{E}_{\mathrm{ref}}}
\left[
V_\phi(s_t,\lambda,\rho_t,\rho_t^+)-y
\right]^2.
\label{eq:app-perf-loss}
\end{equation}
For the cost predictor, let $\ell$ index the expanded future turns of example $e$, and let $\mathbf{u}_{e,\ell}$ denote the observed usage vector. Let $\hat{\mathbf{z}}_{\psi,e,\ell}=\operatorname{MLP}_C(\mathbf{C}_{e}[\ell])$ denote the predicted log usage before the $\exp(\cdot)-1$ transformation. The cost loss is
\begin{equation}
\mathcal{L}_{\mathrm{cost}}(\psi)
=
\frac{1}{|\mathcal{E}_{\mathrm{ref}}|}
\sum_{e\in\mathcal{E}_{\mathrm{ref}}}
\sum_{\ell=0}^{L_e-1}
\left\|
\hat{\mathbf{z}}_{\psi,e,\ell}
-
\log(1+\mathbf{u}_{e,\ell})
\right\|_2^2,
\label{eq:app-cost-loss}
\end{equation}
where the logarithm is applied element-wise. The refiner thus learns to score a given future routing plan according to a predefined performance--cost preference.

\paragraph{Online-training and Final Evaluation.}
After each collection round $q$, we optimize the proposer and refiner on $\mathcal{D}^{(q)}$ and use the updated parameters in the next OnVir round. The three components are optimized independently. For final evaluation, we train all components on the full collected dataset $\mathcal{D}^{(Q)}=\mathcal{D}_0\cup\bigcup_{i=1}^{Q}D_i$, where $Q$ is the number of online rounds. At inference time, for each routing state $s_t$, ProRe samples $S_I$ future plans from the proposer and re-ranks them using the refiner, as described in Sec.~\ref{sec:prore}.

\subsection{Inference and Collection Algorithms}
\label{sec:app-algorithms}

Algorithm~\ref{alg:prore} describes ProRe inference, and Algorithm~\ref{alg:onvir} describes OnVir collection. 

\begin{algorithm}[htbp]
\caption{ProRe: propose-and-refine inference}
\label{alg:prore}
\begin{algorithmic}[1]
\Require Task $x$, preference $\lambda$, proposer $P_\theta$, refiner $(V_\phi,C_\psi)$, candidate count $S_I$
\State Initialize $t\gets0$ and $s_t=(x,h_t,\rho_t)$ with empty interaction and routing histories
\While{task is unfinished and execution budget remains}
    \State Sample $S_I$ complete candidate plans $\mathcal{P}_t=\{\rho_{t,i}^{+}\}_{i=1}^{S_I}$ from $P_\theta(\cdot\mid s_t,\lambda,\rho_t)$
    \For{each $\rho_{t,i}^{+}\in\mathcal{P}_t$}
        \State Predict terminal performance and future usage with $(V_\phi,C_\psi)$; compute $\widehat{U}_r(s_t,\rho_{t,i}^{+};\lambda)$ as in Sec.~\ref{sec:prore}
    \EndFor
    \State $\rho_{t}^{+,\star}\gets\arg\max_{\rho_{t,i}^{+}\in\mathcal{P}_t}\widehat{U}_r(s_t,\rho_{t,i}^{+};\lambda)$
    \State Execute the first macro-action of $\rho_{t}^{+,\star}$ in the real environment
    \State Append the observed transition and usage to the interaction history; update $s_{t+1}$ and $\rho_{t+1}$
    \State $t\gets t+1$
\EndWhile
\State \Return Completed trajectory and observed outcome
\end{algorithmic}
\end{algorithm}

\begin{algorithm}[htbp]
\caption{OnVir: online collection with virtual rollouts}
\label{alg:onvir}
\begin{algorithmic}[1]
\Require Bootstrap trajectories $\mathcal{D}_0$, rounds $Q$, task--preference schedules $\{\mathcal{S}_q\}_{q=1}^{Q}$ with $B$ episodes per task per round, virtual simulations per decision $S_V$, $c_{\mathrm{puct}}$, and $\eta$
\State $\mathcal{D}^{(0)}\gets\mathcal{D}_0$
\For{$q=1,\ldots,Q$}
    \State Train $(P_\theta^q,V_\phi^q,C_\psi^q)$ on $\mathcal{D}^{(q-1)}$ and freeze parameters during collection
    \State $D_q\gets\emptyset$
    \For{each scheduled task--preference pair $(x,\lambda)\in\mathcal{S}_q$}
        \State Initialize $t\gets0$, real state $s_t=(x,h_t,\rho_t)$, and trajectory $\tau\gets\emptyset$
        \While{task is unfinished and execution budget remains}
            \State Set the root prefix to $\rho_t$; initialize its real statistics from completed trajectories in $\mathcal{D}^{(q-1)}\cup D_q$ with the same $(x,\lambda,s_t)$
            \State Initialize real statistics of each first-level child $[\rho_t;a]$ from matching trajectories that executed $a$ at $s_t$; set deeper real statistics and all virtual statistics to zero
            \For{$b=1,\ldots,S_V$}
                \State Select and expand a prefix $\rho$ from the root by PUCT in Eq.~(\ref{eq:onvir-puct}), using $p_\rho(a)\propto P_{\theta^q}(a\mid s_t,\lambda,\rho)$ normalized over executable actions; record path $\mathcal{P}$
                \State Sample completion $\rho^+\sim P_{\theta^q}(\cdot\mid s_t,\lambda,\rho)$ until $\mathrm{EOS}$ or the remaining-budget boundary
                \State $\hat{u}\gets\widehat{U}_r(s_t,[\rho;\rho^+];\lambda)$ using $(V_\phi^q,C_\psi^q)$
                \For{each node $\rho'\in\mathcal{P}$}
                    \State $N^{\mathrm{vir}}(\rho')\gets N^{\mathrm{vir}}(\rho')+1$; $W^{\mathrm{vir}}(\rho')\gets W^{\mathrm{vir}}(\rho')+\hat{u}$
                \EndFor
            \EndFor
            \State Sample root action $a_t$ with probability $N^{\mathrm{vir}}([\rho_t;a])/\sum_{a'\in\mathcal{A}(\rho_t)}N^{\mathrm{vir}}([\rho_t;a'])$
            \If{$D_q$ contains a completed trajectory with the same state--action pair $(s_t,a_t)$}
                \State Reuse its logged model outputs and observed transition
            \Else
                \State Execute $a_t$ in the real environment
            \EndIf
            \State Append the observed transition to $\tau$ and update $s_{t+1}$ and $\rho_{t+1}$
            \State $t\gets t+1$; restart search at the new state
        \EndWhile
        \State $D_q\gets D_q\cup\{\tau\}$ \Comment{Add each completed episode immediately for reuse in later searches}
    \EndFor
    \State $\mathcal{D}^{(q)}\gets\mathcal{D}^{(q-1)}\cup D_q$
\EndFor
\State Train final $(P_\theta,V_\phi,C_\psi)$ on $\mathcal{D}^{(Q)}$ for evaluation
\State \Return Trained ProRe and cumulative real trajectories $\mathcal{D}^{(Q)}$
\end{algorithmic}
\end{algorithm}
\clearpage
\section{Experimental Detail}
\label{sec:app-setup}
\subsection{Benchmarks and LLM Pool}
\label{sec:app-dataset}
\textsc{ScienceWorld} (SW) is a text-based scientific environment in which an agent executes procedural experiments via multi-step commands, with performance measured by the terminal environment score in $[-100,100]$. \textsc{Humanity's Last Exam} (HLE) contains challenging cross-domain questions requiring multi-step reasoning and tool use, where agents may invoke a paid web search tool, and performance is binary correctness. \textsc{SWE-bench Verified} (SWE-V) requires resolving real GitHub issues within repository sandboxes, evaluated by the official test harness. We set the maximum number of environment turns $L$ to 50 for SW and SWE-V, and 30 for HLE, with per-episode cost budgets of 2, 4, and 4 USD, respectively.

Following prior work~\citep{mtrouter}, we construct in-domain (ID) and out-of-domain (OOD) splits by task domain, so that OOD evaluation tests transferability to held-out task families rather than to a random partition of near-duplicate instances. For SW, ID and OOD use disjoint task types, and ID variations are split into train/validation/test partitions with seed 42. For OOD, whereas prior work~\citep{mtrouter} used all remaining task types (over 300 instances), we sample a fixed subset with balanced domain coverage to reduce experimental cost. For HLE, we exclude multimodal questions and split academic categories into ID and OOD groups. For SWE-V, ID and OOD contain disjoint repositories. Statistics for each benchmark are summarized in Table~\ref{tab:dataset-splits}.

\paragraph{Model pool and pricing.}
We construct the LLM pool $\mathcal{M}$ from seven widely used models spanning diverse capability and cost tiers: DeepSeek V4 Flash, DeepSeek V4 Pro, GPT-5.4, GPT-5.4 Mini, GPT-5.4 Nano, Gemini 3.1 Flash-Lite, and MiniMax M3. Table~\ref{tab:model-prices} reports the token prices used throughout the experiments. Input prices correspond to cache misses; cached-input prices are used only in the cache-rate experiments. HLE additionally charges Bocha web search at \$0.00444 per request. SW and SWE-V have no separately billed web-search component.

\subsection{Baselines}
\label{sec:app-baselines}
All methods use the same seven-model pool. Episode-level and multi-turn baselines are trained on the MTRouter data, which comprises two full-episode rollouts of each of the seven LLMs per training instance and five random-switch (roulette-style) trajectories. Episode-level routers encode only the initial query; unless noted, they use the frozen Qwen3-Embedding-0.6B~\citep{qwen3embedding} encoder shared with MTRouter. Learned routers are trained separately for each cost-performance preference $\lambda$, following~\citet{graphrouter}. We describe each baseline below.

\textbf{Cheapest LLM.} Selects the single model with the highest mean utility on the training data under a cost-first preference $(\lambda_p,\lambda_c)=(0.2,0.8)$, and uses it for all evaluation preferences.

\textbf{Strongest LLM.} Selects the single model with the highest mean training utility under a performance-first preference $(\lambda_p,\lambda_c)=(0.8,0.2)$, and uses it for all evaluation preferences.

\textbf{Adaptive LLM.} For each evaluation preference, select the single model with the highest mean training utility under that preference.

\textbf{ColdStartRouter (Cold).} Infers a hierarchical task-profile posterior from the query, predicts per-model performance and cost given that profile, and selects the model with the highest preference utility. Only the Gaussian query posterior, hierarchy latents, and task-conditioned decoders are trained; the query encoder is frozen~\citep{acl2026task}.

\textbf{GraphRouter.} Constructs a query--LLM graph with utility and cost edge features, applies two GNN layers, and classifies the unique best LLM for the query. Routing is performed once from the initial query and kept fixed throughout the episode~\citep{graphrouter}.

\textbf{IRT-Router.} Maps model ability and query discrimination/difficulty to predicted performance via an M-IRT 2PL head, adds a cost head for log-normalized cost, and selects the model maximizing $(1-\lambda)\hat{R}-\lambda\hat{C}$ on the initial query~\citep{song2025irt}.

\textbf{RouterDC.} Applies sample--LLM InfoNCE with top-$K$ positives and bottom-$K$ negatives defined by preference utility, together with a cluster contrastive loss. A query projection is trained on frozen embeddings, and the model with the highest predicted utility is used for the entire episode~\citep{routerdc}.

\textbf{MTRouter.} Jointly embeds interaction history and candidate-model attributes and regresses the terminal task outcome of executing a model at the current turn. It does not take $\lambda$ as input, and at test time greedily selects $\arg\max_a \hat{S}(h_t,a)$~\citep{mtrouter}.

\textbf{MTPref.} Follows the MTRouter protocol on the same single-model and random-switch trajectories, but replaces the unconditioned outcome target with preference utility $(1-\lambda)R-\lambda C$. The architecture is unchanged, and a separate regressor is trained for each $\lambda$~\citep{mtrouter}.

\textbf{SeqRouter.} Trains a turn-level router by offline Q-learning on the official single-model and random-switch data, using Double DQN / fitted Q-iteration~\citep{qu2025latent} with stepwise costs and a terminal performance bonus so that the undiscounted return equals preference utility. It acts by $\arg\max_a Q(h_t,a)$~\citep{seqroute}.

\textbf{DialRouter.} Trains by imitation learning on the same offline data, where the expert action at each state is the observed model with the highest preference utility. A frozen BGE-M3~\citep{bge-m3} retriever fetches similar histories, and a gated classifier (Qwen2.5-0.5B, last three layers unfrozen) predicts the expert model; inference uses retrieval and classification only~\citep{DialRouter}.

\begin{table}
\centering
\caption{Dataset statistics for each benchmark.}
\label{tab:dataset-splits}
\begin{adjustbox}{max width=0.5\linewidth}
\begin{tabular}{lcccccc}
\toprule
Benchmark & ID domains & OOD domains & Train & Val & ID test & OOD test \\
\midrule
SW & 13 task types & 12 task types & 218 & 72 & 74 & 72 \\
HLE & 6 categories & 2 categories & 400 & 100 & 300 & 300 \\
SWE-V & 8 repos & 4 repos & 200 & 100 & 100 & 100 \\
\bottomrule
\end{tabular}
\end{adjustbox}
\end{table}
\begin{table}
\centering
\caption{Token prices used for cost evaluation, in USD (\$) per million tokens.}
\label{tab:model-prices}
\begin{adjustbox}{max width=0.5\linewidth}
\begin{tabular}{lrrr}
\toprule
Model & Input & Cached input & Output \\
\midrule
DeepSeek V4 Flash & 0.140 & 0.0028 & 0.280 \\
DeepSeek V4 Pro & 0.435 & 0.003625 & 0.870 \\
GPT-5.4 & 2.500 & 0.250 & 15.000 \\
GPT-5.4 Mini & 0.750 & 0.075 & 4.500 \\
GPT-5.4 Nano & 0.200 & 0.020 & 1.250 \\
Gemini 3.1 Flash-Lite & 0.250 & 0.025 & 1.500 \\
MiniMax M3 & 0.300 & 0.060 & 1.200 \\
\bottomrule
\end{tabular}
\end{adjustbox}
\end{table}

\subsection{Implementation Details}
\label{sec:app-impl}
Table~\ref{tab:norm-bounds} lists the training-split extrema used by $\operatorname{Norm}_R$ and $\operatorname{Norm}_C$. SW performance uses the environment score range $[-100,100]$, while HLE and SWE-V use binary outcomes in $[0,1]$. Cost bounds are the minimum and maximum episode costs observed on the training split after repricing at the assumed prompt-cache hit rate $r$. The table reports the $r=0$ bounds used in the main experiments and the cost extrema for cache-rate studies on SW and SWE-V at $r=0.5$ and $r=1.0$. Following MTRouter~\citep{mtrouter}, we set the prompt-cache hit rate to $r=0$ by default unless otherwise specified, as in the cache-rate compatibility study.

\begin{table}
\centering
\caption{Min--max bounds used for performance and log-cost normalization. Performance bounds are repeated for each cache rate $r$. HLE is evaluated only at $r=0$.}
\label{tab:norm-bounds}
\begin{adjustbox}{max width=0.7\linewidth}
\footnotesize
\begin{tabular}{llrrrr}
\toprule
Benchmark & $r$ & $\min R$ & $\max R$ & $\min C$ (USD) & $\max C$ (USD) \\
\midrule
SW & $0$ & $-100$ & $100$ & $9.74\times 10^{-4}$ & $1.590$ \\
SW & $0.5$ & $-100$ & $100$ & $5.74\times 10^{-4}$ & $1.267$ \\
SW & $1.0$ & $-100$ & $100$ & $1.69\times 10^{-4}$ & $0.945$ \\
\midrule
HLE & $0$ & $0$ & $1$ & $1.85\times 10^{-4}$ & $2.751$ \\
\midrule
SWE-V & $0$ & $0$ & $1$ & $4.56\times 10^{-4}$ & $3.639$ \\
SWE-V & $0.5$ & $0$ & $1$ & $9.66\times 10^{-4}$ & $2.379$ \\
SWE-V & $1.0$ & $0$ & $1$ & $5.14\times 10^{-4}$ & $1.233$ \\
\bottomrule
\end{tabular}
\end{adjustbox}
\end{table}

Before evaluating episode-level routers and heuristic methods, we evaluate each single-model policy by running that model for the full episode. Consequently, for router baselines that select a model solely from the initial query, we do not reroll the selected LLM. Instead, we reuse the previously collected single-model trajectory for that LLM on the same instance and report its terminal performance and cost, thereby reducing evaluation cost.

For ProRe, the proposer samples $S_I=8$ complete plans and retains the most recent $L_h=8$ interaction turns. The maximum macro-action duration is $N=L/10$, giving $N=5$ on SW and SWE-V and $N=3$ on HLE. ProRe is initialized from $\mathcal{D}_0$ and then updated with OnVir for $Q=3$ rounds that collect $B=4$ real trajectories per instance per round. Concretely, $\mathcal{D}_0$ contains one single-model episode per LLM, so each instance has $7+12=19$ episodes. Virtual rollout of OnVir uses a search budget of $S_V=128$. Initialization uses $5$ epochs with early stopping (minimum $3$ epochs, patience $2$), and each subsequent online round trains for $1$ epoch under the same rule. For MCTS action selection, we set $c_{\mathrm{puct}}=1.5$ and $\eta=0.5$ in fixed mode.

The text embedder is a frozen Qwen3-Embedding-0.6B~\citep{qwen3embedding} encoder with last-token pooling. Each task or history segment is truncated to $2048$ tokens before encoding. The resulting $1024$-dimensional embeddings are projected into a $d=512$ hidden space. The proposer is a $2$-layer Transformer decoder with $8$ heads. Both refiner encoders use the same depth and width, with dropout $0.1$. We train with AdamW at learning rate $1\times 10^{-4}$, weight decay $1\times 10^{-4}$, gradient clipping $1.0$, and batch size $64$.

For all implementations, we follow MTRouter\footnote{\url{https://github.com/ZhangYiqun018/MTRouter}}~\citep{mtrouter}. Although the original paper does not report SWE-V results, its official repository includes the corresponding implementation. For episode-level and multi-turn routers, we use the training and validation splits described in Appendix~\ref{sec:app-dataset}. For ProRe and OnVir, we further split the original training tasks into training and validation subsets at an 8:2 ratio by task ID, ensuring that all trajectories from the same task remain in the same subset. The held-out validation set is used for ablation studies and checkpoint selection. The proposer and refiner use different training-example construction methods, described in Appendix~\ref{sec:app-training}. Table~\ref{tab:prore-train-dist} reports the average counts over the three preferences. Following~\citet{graphrouter,acl2026task}, the three preferences are trained separately on the same task split. All experiments are conducted on eight NVIDIA L40 GPUs, with a total experimental cost of approximately 3000 USD. For the DeepSeek-V4 series, we use the preview version.

Following~\citet{graphrouter, acl2026task}, the three preferences are trained separately on the same task split.  All experiments are conducted using eight NVIDIA L40 GPUs. The total experimental cost is approximately 3000 USD. For the DeepSeek-V4 series, we use the preview version.

\begin{table}[t]
\centering
\caption{ProRe training and validation counts after the 8:2 task split, averaged over the three preferences. Episodes count complete task-execution trajectories. Proposer examples are states with at least two distinct future plans. Refiner examples are shared by the cost and performance heads.}
\label{tab:prore-train-dist}
\begin{adjustbox}{max width=\linewidth,center}
\footnotesize
\begin{tabular}{cccccc}
\toprule
Benchmark & Split & Tasks & Episodes & Proposer examples & Refiner examples \\
\midrule
SW & Train & 175 & 3325 & 1438 & 22197 \\
SW & Val & 43 & 817 & 374 & 6119 \\
HLE & Train & 312 & 5928 & 1797 & 40069 \\
HLE & Val & 88 & 1672 & 434 & 11479 \\
SWE-V & Train & 158 & 3001 & 956 & 12820 \\
SWE-V & Val & 42 & 798 & 254 & 3354 \\
\bottomrule
\end{tabular}
\end{adjustbox}
\end{table}

\subsection{Trajectory Replay during Collection}
\label{sec:app-replay}
As described in Sec.~\ref{sec:onvir}, each completed trajectory is saved into $D_q$ immediately, so later collections in the same round can reuse earlier outcomes. Concretely, the collector indexes all previously executed prefixes, including the $\mathcal{D}_0$ single-model trajectories and trajectories from earlier online rounds. When the macro-action selected at $s_t$ matches a stored continuation for the same model, OnVir replays the stored model outputs instead of invoking a new model call. 


Replay must place the new episode back on the historical trajectory. On SW and HLE, the environment state is the dialogue, so replay just appends the stored messages. On SWE-V, actions modify the workspace. We propose to replay the extracted command sequence that produced the matched state, run those commands in the current Docker code, and restore the stored transcript so that the following state matches the historical prefix.

Table~\ref{tab:replay-rates} reports replay rates across the nine official OnVir runs. A replayed step is one whose \texttt{recovered\_from} field names the source trajectory. Sources beginning with \texttt{d0:} are historical baseline trajectories; the remaining identifiers are prefixes executed by search in earlier online rounds. The results show that across all three benchmarks, $38.3\%$ of online model steps are replayed. However, such a replay is much weaker for traditional real-rollout MCTS. For the same $50$ training tasks at preference $(\lambda_p,\lambda_c)=(0.2,0.8)$ as in the main experiments of our main paper, even with $16$ live rollouts per task, the search tree remains shallow. Consequently, a rollout restores very little of the trajectory and must execute nearly the entire episode from scratch. As shown in Table~\ref{tab:replay-mcts50}, OnVir replays $59.0\%$ of model steps on SW and $41.4\%$ on SWE-V, whereas traditional MCTS replays only $2.5\%$ and $4.0\%$. Overall, these results demonstrate the data-efficiency advantage of OnVir.

\begin{table}[t]
\centering
\caption{OnVir replay during collection. Online model steps count environment turns with \texttt{source=online}. Replayed steps match a stored prefix and issue no new model call. $\mathcal{D}_0$ and earlier rounds partition the replayed steps.}
\label{tab:replay-rates}
\begin{adjustbox}{max width=\linewidth}
\begin{tabular}{lrrrr}
\toprule
Benchmark & Online steps & Replayed & From $\mathcal{D}_0$ & From earlier rounds \\
\midrule
SW & 218{,}720 & 110{,}238 (50.4\%) & 79{,}432 & 30{,}806 \\
SWE-V & 100{,}020 & 41{,}041 (41.0\%) & 33{,}799 & 7{,}242 \\
HLE & 261{,}200 & 70{,}952 (27.2\%) & 54{,}321 & 16{,}631 \\
\midrule
Total & 579{,}940 & 222{,}231 (38.3\%) & 167{,}552 & 54{,}679 \\
\bottomrule
\end{tabular}
\end{adjustbox}
\end{table}

\begin{table}[t]
\centering
\caption{Replay on the same $50$ tasks at $(\lambda_p,\lambda_c)=(0.2,0.8)$ in the main experimental results in the main body. OnVir counts online collection steps. Traditional MCTS counts the $16$ live rollouts per task.}
\label{tab:replay-mcts50}
\begin{adjustbox}{max width=\linewidth}
\begin{tabular}{llrrr}
\toprule
Benchmark & Collector & New steps & Replayed steps & Replay rate \\
\midrule
\multirow{2}{*}{SW} & OnVir & 7{,}843 & 11{,}297 & 59.0\% \\
 & Traditional MCTS & 17{,}637 & 450 & 2.5\% \\
\midrule
\multirow{2}{*}{SWE-V} & OnVir & 4{,}307 & 3{,}043 & 41.4\% \\
 & Traditional MCTS & 10{,}662 & 450 & 4.0\% \\
\bottomrule
\end{tabular}
\end{adjustbox}
\end{table}
\clearpage
\section{Additional Experimental Results}
\label{sec:app-results}

\begin{table*}[t]
\centering
\caption{Utility of ProRe variants on SW and SWE-V. Cost, Bal., and Perf.\ denote cost-first, balance, and performance-first preferences. ID/OOD Sum aggregates the three preferences, and Overall averages the two sums. Best U (and Sum) in each dataset block is in \textbf{bold}. Ours matches Table~\ref{tab:main-results}.}
\label{tab:prore-design-ablation-full}
\begin{adjustbox}{max width=\textwidth}
\scriptsize
\begin{tabular}{@{}llccccccccc@{}}
\toprule
\multirow{2}{*}{\textbf{Dataset}} & \multirow{2}{*}{\textbf{Variant}}
 & \multicolumn{4}{c}{\textbf{In-Domain}}
 & \multicolumn{4}{c}{\textbf{OOD}}
 & \multicolumn{1}{c}{\multirow[c]{2}{*}{\textbf{Overall} $\uparrow$}} \\
\cmidrule(lr){3-6}\cmidrule(lr){7-10}
 & & \textbf{Cost} & \textbf{Bal.} & \textbf{Perf.} & \textbf{Sum}
 & \textbf{Cost} & \textbf{Bal.} & \textbf{Perf.} & \textbf{Sum} & \\
\midrule
\multirow{8}{*}{\rotatebox{90}{\textbf{SW}}}
 & Ours & -0.12 & 0.16 & 0.50 & 0.54 & \textbf{-0.15} & 0.10 & 0.38 & \textbf{0.33} & \textbf{0.44} \\
 & w/o Macro-action & \textbf{-0.11} & \textbf{0.18} & \textbf{0.52} & \textbf{0.59} & \textbf{-0.15} & 0.10 & 0.33 & 0.28 & \textbf{0.44} \\
 & w/o Refiner & -0.14 & 0.14 & 0.50 & 0.50 & -0.18 & 0.09 & \textbf{0.39} & 0.30 & 0.40 \\
 & w/o Proposer & \textbf{-0.11} & 0.13 & 0.50 & 0.52 & -0.28 & 0.10 & \textbf{0.39} & 0.21 & 0.37 \\
 & w/o Plan Condition & -0.14 & \textbf{0.18} & 0.50 & 0.54 & -0.16 & 0.10 & 0.33 & 0.27 & 0.41 \\
 & w/o Rerank & -0.13 & 0.15 & 0.48 & 0.50 & -0.18 & 0.10 & 0.33 & 0.25 & 0.38 \\
 & Joint $\lambda$ & -0.14 & 0.16 & 0.48 & 0.50 & -0.16 & 0.10 & 0.36 & 0.30 & 0.40 \\
\midrule
\multirow{8}{*}{\rotatebox{90}{\textbf{SWE-V}}}
 & Ours & -0.23 & 0.06 & \textbf{0.42} & 0.25 & \textbf{-0.27} & \textbf{0.07} & \textbf{0.41} & \textbf{0.21} & \textbf{0.23} \\
 & w/o Macro-action & \textbf{-0.18} & \textbf{0.11} & 0.41 & \textbf{0.34} & -0.29 & 0.06 & 0.35 & 0.12 & \textbf{0.23} \\
 & w/o Refiner & -0.26 & 0.00 & 0.36 & 0.10 & -0.28 & 0.04 & 0.30 & 0.06 & 0.08 \\
 & w/o Proposer & -0.23 & 0.06 & 0.40 & 0.23 & -0.34 & -0.01 & 0.36 & 0.01 & 0.12 \\
 & w/o Plan Condition & -0.27 & 0.09 & 0.38 & 0.20 & -0.29 & 0.06 & 0.38 & 0.15 & 0.18 \\
 & w/o Rerank & -0.25 & 0.03 & 0.33 & 0.11 & -0.29 & 0.00 & 0.32 & 0.03 & 0.07 \\
 & Joint $\lambda$ & -0.30 & 0.07 & 0.41 & 0.18 & -0.30 & 0.06 & \textbf{0.41} & 0.17 & 0.18 \\
\bottomrule
\end{tabular}
\end{adjustbox}
\end{table*}

\begin{table}[t]
\centering
\caption{Utility of multi-turn routers trained on MTRouter data and OnVir-collected data. ID/OOD Sum aggregates the three preferences, and Overall averages the two sums. Within each benchmark and data source, the best value in each column is in \textbf{bold}.}
\label{tab:onvir-baselines}
\begin{adjustbox}{max width=\linewidth}
\scriptsize
\begin{tabular}{@{}lllccccccccc@{}}
\toprule
\multirow{2}{*}{\textbf{Dataset}} & \multirow{2}{*}{\textbf{Data}} & \multirow{2}{*}{\textbf{Method}}
 & \multicolumn{4}{c}{\textbf{In-Domain}}
 & \multicolumn{4}{c}{\textbf{OOD}}
 & \multicolumn{1}{c}{\multirow[c]{2}{*}{\textbf{Overall} $\uparrow$}} \\
\cmidrule(lr){4-7}\cmidrule(lr){8-11}
 & & & \multicolumn{1}{c}{\textbf{Cost}} & \multicolumn{1}{c}{\textbf{Bal.}} & \multicolumn{1}{c}{\textbf{Perf.}} & \multicolumn{1}{c}{\textbf{Sum}}
 & \multicolumn{1}{c}{\textbf{Cost}} & \multicolumn{1}{c}{\textbf{Bal.}} & \multicolumn{1}{c}{\textbf{Perf.}} & \multicolumn{1}{c}{\textbf{Sum}} & \multicolumn{1}{c}{} \\
\midrule

\multirow[c]{4}{*}{\rotatebox{90}{\textbf{SW}}} & \multirow[c]{2}{*}{MT} & MTPref & -0.18 & 0.10 & \textbf{0.42} & 0.34 & -0.21 & 0.02 & 0.32 & 0.13 & 0.24 \\

 & & \textbf{Ours} & \textbf{-0.13} & \textbf{0.11} & \textbf{0.42} & \textbf{0.40} & \textbf{-0.18} & \textbf{0.09} & \textbf{0.39} & \textbf{0.30} & \textbf{0.35} \\
\cmidrule{2-12}

 & \multirow[c]{2}{*}{OnVir} & MTPref & -0.19 & 0.15 & 0.44 & 0.40 & -0.21 & \textbf{0.10} & 0.32 & 0.21 & 0.31 \\

 & & \textbf{Ours} & \textbf{-0.12} & \textbf{0.16} & \textbf{0.50} & \textbf{0.54} & \textbf{-0.15} & \textbf{0.10} & \textbf{0.38} & \textbf{0.33} & \textbf{0.44} \\
\midrule

\multirow[c]{4}{*}{\rotatebox{90}{\textbf{SWE-V}}} & \multirow[c]{2}{*}{MT} & MTPref & \textbf{-0.24} & \textbf{0.01} & 0.32 & \textbf{0.09} & \textbf{-0.29} & -0.04 & 0.31 & -0.02 & \textbf{0.04} \\

 & & \textbf{Ours} & -0.36 & -0.02 & \textbf{0.35} & -0.03 & -0.35 & \textbf{0.03} & \textbf{0.40} & \textbf{0.08} & 0.03 \\
\cmidrule{2-12}

 & \multirow[c]{2}{*}{OnVir} & MTPref & -0.28 & 0.03 & 0.36 & 0.11 & -0.31 & -0.03 & 0.36 & 0.02 & 0.07 \\

 & & \textbf{Ours} & \textbf{-0.23} & \textbf{0.06} & \textbf{0.42} & \textbf{0.25} & \textbf{-0.27} & \textbf{0.07} & \textbf{0.41} & \textbf{0.21} & \textbf{0.23} \\
\bottomrule
\end{tabular}
\end{adjustbox}
\vspace{-10pt}
\end{table}

\paragraph{Supplementary Ablation of the Design of ProRe.}
Beyond the ablations in the main text, we evaluate two further variants in Table~\ref{tab:prore-design-ablation-full}. The results reveal two findings. First, replacing re-ranking with per-state MCTS, which searches for the best macro-action at every state, lowers utility, with a larger drop on SWE-V. For example, the Overall utility decreases from $0.44$ to $0.38$ on SW and from $0.23$ to $0.07$ on SWE-V. This indicates that the proposer already concentrates on a few high-quality plans, while MCTS introduces many additional candidates that interfere with ranking rather than improving it. Second, training a single checkpoint on all three preferences causes a mild drop. For example, the Overall utility decreases from $0.44$ to $0.40$ on SW and from $0.23$ to $0.18$ on SWE-V, suggesting that different preferences may conflict within a shared model or that the training data may be insufficient. We leave scaling joint preference training on large-scale data to future work.

\paragraph{Ablation of Different Data Sources.}
To study how MTRouter data affects our method, we additionally train ProRe on MTRouter data, supplementing the OnVir study in Sec.~\ref{sec:results}. Table~\ref{tab:onvir-baselines} shows that on the same data source, ProRe exceeds MTPref on SW under both sources, raising Overall from $0.24$ to $0.35$ on MTRouter data and from $0.31$ to $0.44$ on OnVir data. On SWE-V with MTRouter data, the two methods are close, with MTPref attaining an Overall of $0.04$ and ProRe attaining $0.03$. These comparisons support the effectiveness of ProRe when training data are held fixed. For a fixed method, training on OnVir-collected data improves Overall over training on MTRouter data for both MTPref and ProRe. Online collection, therefore, yields higher-quality trajectories and provides supervision that is closer to the expert routing policy than MTRouter data.
\begin{table*}[t]
\centering
\caption{In-domain utility of cache-rate variants. Dataset Sum aggregates the three preferences; Overall averages the two dataset sums. Best Overall in each $r$ block is in \textbf{bold}. Absolute utilities are not comparable across $r$.}
\label{tab:cache-rate-full}
\begin{adjustbox}{max width=\textwidth}
\scriptsize
\begin{tabular}{@{}llccccccccc@{}}
\toprule
\multirow{2}{*}{$r$} & \multirow{2}{*}{\textbf{Method}}
 & \multicolumn{4}{c}{\textbf{SW}}
 & \multicolumn{4}{c}{\textbf{SWE-V}}
 & \multicolumn{1}{c}{\multirow[c]{2}{*}{\shortstack[c]{\textbf{Overall}\\\textbf{Sum} $\uparrow$}}} \\
\cmidrule(lr){3-6}\cmidrule(lr){7-10}
 & & \textbf{Cost} & \textbf{Bal.} & \textbf{Perf.} & \textbf{Sum}
 & \textbf{Cost} & \textbf{Bal.} & \textbf{Perf.} & \textbf{Sum} & \\
\midrule
 \multirow{5}{*}{$1.0$} & Repricing & -0.05 & 0.16 & 0.49 & 0.60 & -0.11 & 0.16 & 0.43 & 0.48 & \underline{0.54} \\
 & Retrain & -0.05 & 0.19 & 0.47 & 0.61 & -0.10 & 0.16 & 0.45 & 0.51 & \textbf{0.56} \\
 & w/o Proposer & -0.08 & 0.20 & 0.43 & 0.55 & -0.15 & 0.15 & 0.45 & 0.45 & 0.50 \\
 & MTPref & -0.08 & 0.19 & 0.46 & 0.57 & -0.14 & 0.16 & 0.47 & 0.49 & 0.53 \\
 & Adaptive & -0.07 & 0.15 & 0.47 & 0.55 & -0.13 & 0.12 & 0.41 & 0.40 & 0.48 \\
\cmidrule{1-11}
 \multirow{5}{*}{$0.5$} & Repricing & -0.10 & 0.16 & 0.44 & 0.50 & -0.13 & 0.08 & 0.44 & 0.39 & \underline{0.45} \\
 & Retrain & -0.10 & 0.17 & 0.44 & 0.51 & -0.18 & 0.11 & 0.50 & 0.43 & \textbf{0.47} \\
 & w/o Proposer & -0.12 & 0.14 & 0.43 & 0.45 & -0.21 & 0.05 & 0.43 & 0.27 & 0.36 \\
 & MTPref & -0.09 & 0.17 & 0.44 & 0.52 & -0.20 & 0.06 & 0.38 & 0.24 & 0.38 \\
 & Adaptive & -0.15 & 0.09 & 0.45 & 0.39 & -0.17 & 0.09 & 0.38 & 0.30 & 0.35 \\
\bottomrule
\end{tabular}
\end{adjustbox}
\end{table*}

\paragraph{Collection Search Budget.}
In the main body, we adopt $S_V=128$ virtual rollouts for OnVir. As described in Appendix~\ref{sec:app-impl}, we split the original training set into training and validation subsets in an 8:2 ratio, with the training split used to train ProRe. Here we use the held-out validation split to examine the effect of different numbers of virtual rollouts. Concretely, we group examples by the routing context $(s_t,\lambda,\rho_t)$ and retain only groups that contain at least two distinct observed future plans. For each group, we run MCTS with virtual rollouts under a total budget of $S_V=128$ and record the visit counts of the root's child nodes at simulation counts of $S_V\in\{8,16,32,64,128\}$. We report Hit@1, the fraction of cases where the executed root action matches the logged oracle, Oracle expanded, the fraction where any simulation visited the oracle, Agreement with $S_V=128$, the fraction where the executed action is unchanged relative to the full budget, and logged regret, the utility gap between the executed action and the best logged first action. 

\begin{figure}[t]
\centering
\includegraphics[width=\linewidth]{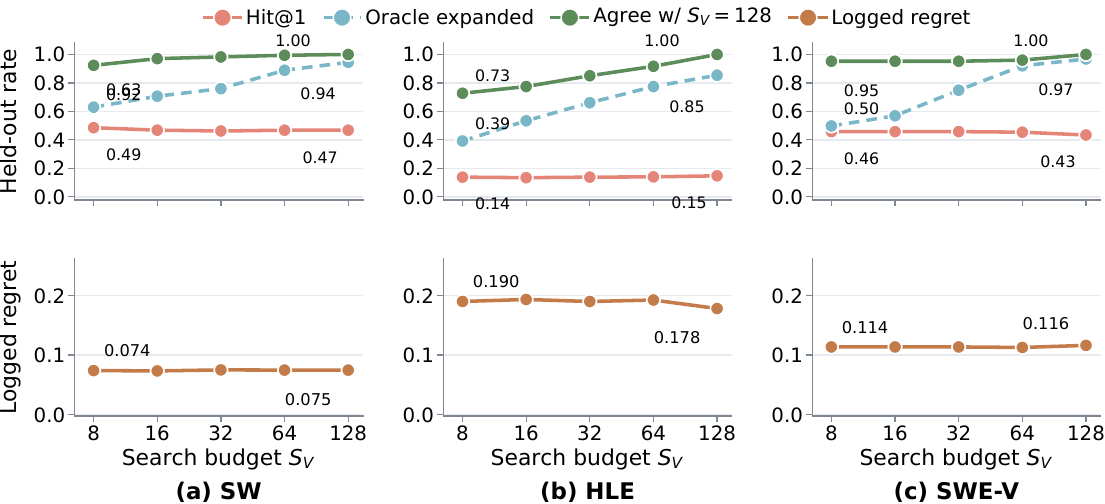}
\caption{Offline search-budget $S_V$ ablation. Metrics are averaged over three preferences on held-out root states. Hit@1 measures whether the visit-argmax action matches the logged oracle; Oracle expanded indicates whether any simulation visited the oracle; Agreement measures whether the executed root action matches that selected with $S_V{=}128$. Logged regret is the utility gap relative to the best logged-first action.}
\label{fig:search-budget}
\end{figure}

 Fig.~\ref{fig:search-budget} shows the results. As the budget increases, Oracle expanded rises monotonically, but Hit@1 and logged regret remain nearly flat. Agreement with $S_V=128$ is already $0.92$--$0.95$ at $S_V=8$ on SW and SWE-V, indicating that extra simulations rarely change the most probable action. On HLE, Agreement starts lower at $0.73$ and rises with the budget, so additional search can still affect the executed action in some scenarios. Overall, since virtual rollouts are much cheaper than real environment rollouts, $S_V=128$ or a larger budget is a reasonable default.

\begin{figure}[t]
\centering
\includegraphics[width=\linewidth]{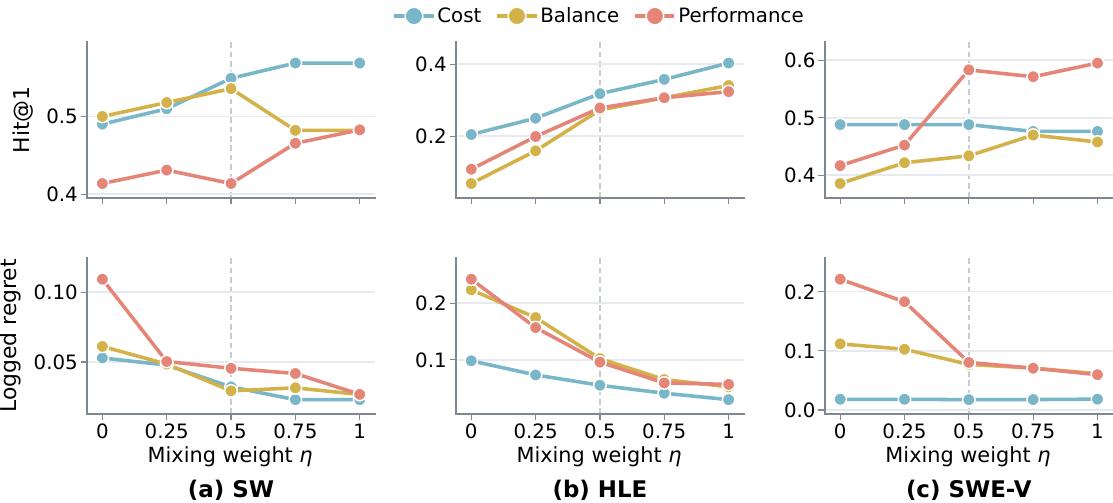}
\caption{Held-out mixing-coefficient ablation at the last collection round. The dashed vertical line is the collection setting $\eta{=}0.5$. Hit@1 is whether visit-argmax matches the logged oracle first action. Logged regret is the utility gap between the executed action and the best logged first action.}
\label{fig:eta-mix}
\end{figure}

\paragraph{Collection Mixing Coefficient.}
When a node has both real and virtual statistics, OnVir mixes them as $Q_\eta=\eta Q^{\mathrm{real}}+(1-\eta)Q^{\mathrm{vir}}$, as described in Sec.~\ref{sec:onvir}. Collection uses $\eta=0.5$ in the main experiment. To study this choice, we evaluate the last collection round on a held-out validation split, following the protocol in the collection search budget ablation. We freeze the checkpoint from the previous round, warm-start real backups from earlier trajectories, and resimulate with $\eta\in\{0,0.25,0.5,0.75,1\}$ at $S_V=128$ using visit-argmax. Fig.~\ref{fig:eta-mix} reports Hit@1 and logged regret. The results show that increasing $\eta$ generally improves Hit@1, with clear gains on HLE and SWE-V and a non-monotone effect on SW. Logged regret decreases consistently across benchmarks and preferences, indicating that trusting real statistics more shrinks the utility gap even when Hit@1 is flat. Given that Hit@1 declines for some preferences, we set the mixing coefficient to the intermediate value $\eta=0.5$.

\begin{figure}[t]
\centering
\includegraphics[width=\linewidth]{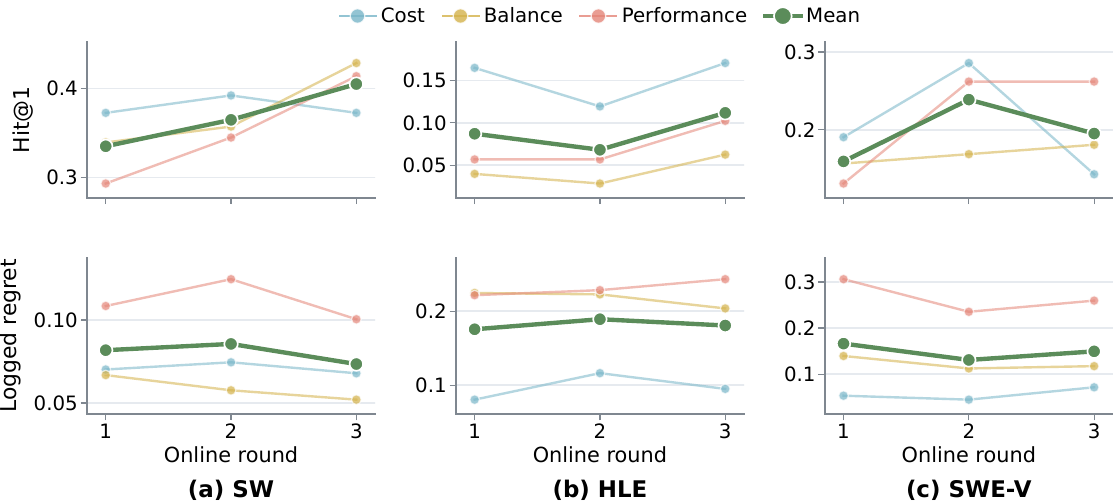}
\caption{Held-out online-training ablation. Rounds 1--3 are ProRe checkpoints trained on $\mathcal{D}_0$, $\mathcal{D}_0{\cup}D_1$, and $\mathcal{D}_0{\cup}D_1{\cup}D_2$. Hit@1 is whether sample-and-re-rank matches the logged oracle first action. Logged regret is the utility gap between the executed action and the best logged first action. The mean is the unweighted average over the three preferences.}
\label{fig:online-rounds}
\end{figure}

\paragraph{Effect of Online Learning on Performance of ProRe.}
OnVir updates ProRe after each collection round. To test whether these updates help, we evaluate checkpoints from rounds 1, 2, and 3 on the same held-out validation split, following the protocol in the collection search budget ablation. Fig.~\ref{fig:online-rounds} reports Hit@1 and logged regret for the three preferences and their mean. Averaged over preferences, Hit@1 improves from round 1 to round 3 on all three benchmarks, and logged regret decreases in most benchmark--preference cells. The gains are steady on SW, whereas HLE and SWE-V show minor fluctuations but remain above round 1. Iterative online training, therefore, improves ProRe in most settings while a three-round schedule is sufficient, and extending it is unlikely to change the final data quality.

\begin{table}[t]
\centering
\caption{Our performance estimator versus two pretrained reward models ($1500$ examples per benchmark). Pairwise is ranking accuracy on pairs with distinct targets. RMSE applies only to Ours. The best Spearman, Pearson, and pairwise values in each benchmark are in \textbf{bold}.}
\label{tab:rm-heldout}
\begin{adjustbox}{max width=\linewidth}
\small
\begin{tabular}{@{}llcccc@{}}
\toprule
\textbf{Benchmark} & \textbf{Method} & \textbf{Spearman} & \textbf{Pearson} & \textbf{Pairwise} & \textbf{RMSE} \\
\midrule
\multirow{3}{*}{SW}
 & Ours & \textbf{0.664} & \textbf{0.704} & \textbf{77.5\%} & 0.266 \\
 & Skywork & 0.203 & 0.112 & 57.9\% & --- \\
 & ArmoRM & $-0.065$ & 0.013 & 47.1\% & --- \\
\midrule
\multirow{3}{*}{SWE-V}
 & Ours & \textbf{0.473} & \textbf{0.485} & \textbf{78.4\%} & 0.447 \\
 & Skywork & 0.083 & 0.059 & 55.0\% & --- \\
 & ArmoRM & $-0.045$ & $-0.022$ & 46.8\% & --- \\
\midrule
\multirow{3}{*}{HLE}
 & Ours & \textbf{0.134} & \textbf{0.216} & \textbf{64.9\%} & 0.270 \\
 & Skywork & 0.012 & 0.017 & 51.2\% & --- \\
 & ArmoRM & $-0.052$ & $-0.071$ & 43.8\% & --- \\
\bottomrule
\end{tabular}
\end{adjustbox}
\end{table}

\paragraph{Performance Head versus Pretrained Reward Models.}
Inspired by SeqRouter~\citep{seqroute}, which uses reward models to estimate immediate turn rewards, we consider pretrained reward models as an alternative to our learned performance estimator. Following the previous ablation setup, we use the held-out validation split and sample $500$ predictor examples per preference for each benchmark, each containing the task description, interaction history, and terminal performance. We compare with Skywork-Reward-V2-Llama-3.1-8B~\citep{liu2025skywork} and ArmoRM-Llama3-8B-v0.1~\citep{rewardmodel}, the latter used in SeqRouter.  Since reward-model scores and task returns are not on the same scale, we report Spearman and Pearson correlations and pairwise ranking accuracy. Performance RMSE is reported only for our estimator in Table~\ref{tab:rm-heldout}. Our estimator ranks pairs substantially better than both chat reward models on all three benchmarks. Skywork is only slightly above chance on SW and SWE-V, while ArmoRM is at or below chance.  We attribute this to the reward model aligning with human preferences rather than terminal task performance, and to the difficulty of predicting terminal performance in long-horizon tasks without task-specific fine-tuning.

\begin{table*}[t]
\centering
\caption{Main comparison in Table~\ref{tab:main-results} repriced at the real cache rate.}
\label{tab:main-results-billed}
\begin{adjustbox}{max width=\textwidth}
\scriptsize
\begin{tabular}{@{}lllccYccYccYZccYccYccYZZ@{}}
\toprule
\multirow{3}{*}{\textbf{Data}} & \multirow{3}{*}{\textbf{Group}} & \multirow{3}{*}{\textbf{Method}}
 & \multicolumn{10}{c}{\textbf{In-Domain}}
 & \multicolumn{10}{c}{\textbf{OOD}}
 & \multicolumn{1}{c}{\multirow[c]{3}{*}{\textbf{Overall} $\uparrow$}} \\
\cmidrule(lr){4-13}\cmidrule(lr){14-23}
 &  &  & \multicolumn{3}{c}{\textbf{Cost}}
 & \multicolumn{3}{c}{\textbf{Balance}}
 & \multicolumn{3}{c}{\textbf{Performance}}
 & \multicolumn{1}{c}{\multirow[c]{2}{*}{\textbf{Sum} $\uparrow$}}
 & \multicolumn{3}{c}{\textbf{Cost}}
 & \multicolumn{3}{c}{\textbf{Balance}}
 & \multicolumn{3}{c}{\textbf{Performance}}
 & \multicolumn{1}{c}{\multirow[c]{2}{*}{\textbf{Sum} $\uparrow$}} & \multicolumn{1}{c}{} \\
\cmidrule(lr){4-6}\cmidrule(lr){7-9}\cmidrule(lr){10-12}
\cmidrule(lr){14-16}\cmidrule(lr){17-19}\cmidrule(lr){20-22}
 &  &  & C$\downarrow$ & P$\uparrow$ & \multicolumn{1}{c}{U$\uparrow$}
 & C$\downarrow$ & P$\uparrow$ & \multicolumn{1}{c}{U$\uparrow$}
 & C$\downarrow$ & P$\uparrow$ & \multicolumn{1}{c}{U$\uparrow$} & \multicolumn{1}{c}{}
 & C$\downarrow$ & P$\uparrow$ & \multicolumn{1}{c}{U$\uparrow$}
 & C$\downarrow$ & P$\uparrow$ & \multicolumn{1}{c}{U$\uparrow$}
 & C$\downarrow$ & P$\uparrow$ & \multicolumn{1}{c}{U$\uparrow$} & \multicolumn{1}{c}{} & \multicolumn{1}{c}{} \\
\midrule
\multirow{12}{*}{\rotatebox{90}{\textbf{SW}}} & \multirow{3}{*}{Heuristic} & Cheapest & 0.26 & 0.50 & -0.10 & 0.26 & 0.50 & 0.12 & 0.26 & 0.50 & 0.35 & 0.37 & 0.22 & 0.46 & \underline{-0.08} & 0.22 & 0.46 & \underline{0.12} & 0.22 & 0.46 & 0.32 & \underline{0.36} & 0.37 \\
 &  & Strongest & 0.27 & 0.63 & \underline{-0.09} & 0.27 & 0.63 & \underline{0.18} & 0.27 & 0.63 & 0.45 & \underline{0.54} & 0.33 & 0.45 & -0.18 & 0.33 & 0.45 & 0.06 & 0.33 & 0.45 & 0.29 & 0.17 & 0.36 \\
 &  & Adaptive & 0.26 & 0.50 & -0.10 & 0.27 & 0.63 & \underline{0.18} & 0.27 & 0.63 & 0.45 & 0.53 & 0.22 & 0.46 & \underline{-0.08} & 0.33 & 0.45 & 0.06 & 0.33 & 0.45 & 0.29 & 0.27 & \underline{0.40} \\
\cmidrule{2-24}
 & \multirow{4}{*}{\shortstack{Episode-\\level}} & ColdStart & 0.25 & 0.55 & \underline{-0.09} & 0.26 & 0.55 & 0.15 & 0.25 & 0.55 & 0.39 & 0.45 & 0.25 & 0.43 & -0.11 & 0.26 & 0.43 & 0.09 & 0.26 & 0.43 & 0.29 & 0.27 & 0.36 \\
 &  & GraphRouter & 0.26 & 0.50 & -0.10 & 0.26 & 0.50 & 0.12 & 0.26 & 0.50 & 0.35 & 0.37 & 0.22 & 0.46 & \underline{-0.08} & 0.22 & 0.46 & \underline{0.12} & 0.22 & 0.46 & 0.32 & \underline{0.36} & 0.37 \\
 &  & IRT-Router & 0.25 & 0.55 & \underline{-0.09} & 0.26 & 0.53 & 0.14 & 0.26 & 0.55 & 0.39 & 0.44 & 0.22 & 0.46 & -0.09 & 0.25 & 0.43 & 0.09 & 0.25 & 0.43 & 0.29 & 0.29 & 0.37 \\
 &  & RouterDC & 0.34 & 0.65 & -0.14 & 0.37 & 0.59 & 0.11 & 0.41 & 0.61 & 0.40 & 0.37 & 0.35 & 0.47 & -0.18 & 0.39 & 0.46 & 0.04 & 0.43 & 0.41 & 0.24 & 0.10 & 0.24 \\
\cmidrule{2-24}
 & \multirow{5}{*}{\shortstack{Multi-\\turn}} & MTRouter & 0.46 & 0.70 & -0.23 & 0.46 & 0.70 & 0.12 & 0.46 & 0.70 & \underline{0.47} & 0.36 & 0.52 & 0.55 & -0.31 & 0.52 & 0.55 & 0.01 & 0.52 & 0.55 & 0.33 & 0.03 & 0.20 \\
 &  & MTPref & 0.29 & 0.63 & -0.11 & 0.31 & 0.60 & 0.14 & 0.34 & 0.63 & 0.44 & 0.47 & 0.32 & 0.49 & -0.16 & 0.36 & 0.49 & 0.06 & 0.35 & 0.51 & \underline{0.34} & 0.24 & 0.36 \\
 &  & SeqRouter & 0.33 & 0.43 & -0.18 & 0.34 & 0.58 & 0.12 & 0.43 & 0.57 & 0.37 & 0.31 & 0.35 & 0.40 & -0.20 & 0.35 & 0.52 & 0.08 & 0.45 & 0.46 & 0.28 & 0.16 & 0.24 \\
 &  & DialRouter & 0.39 & 0.58 & -0.19 & 0.37 & 0.55 & 0.09 & 0.36 & 0.63 & 0.43 & 0.33 & 0.36 & 0.46 & -0.20 & 0.37 & 0.51 & 0.07 & 0.35 & 0.50 & 0.33 & 0.20 & 0.27 \\
\cmidrule{3-24}
 &  & \textbf{Ours} & 0.17 & 0.63 & \textbf{-0.01} & 0.18 & 0.66 & \textbf{0.24} & 0.20 & 0.71 & \textbf{0.53} & \textbf{0.76} & 0.20 & 0.60 & \textbf{-0.04} & 0.23 & 0.55 & \textbf{0.16} & 0.25 & 0.57 & \textbf{0.41} & \textbf{0.53} & \textbf{0.65} \\
\midrule
\multirow{12}{*}{\rotatebox{90}{\textbf{HLE}}} & \multirow{3}{*}{Heuristic} & Cheapest & 0.52 & 0.18 & -0.38 & 0.52 & 0.18 & \underline{-0.17} & 0.52 & 0.18 & 0.04 & -0.51 & 0.49 & 0.20 & \underline{-0.35} & 0.49 & 0.20 & \textbf{-0.14} & 0.49 & 0.20 & 0.06 & -0.43 & -0.47 \\
 &  & Strongest & 0.64 & 0.30 & -0.45 & 0.64 & 0.30 & \underline{-0.17} & 0.64 & 0.30 & \textbf{0.12} & -0.50 & 0.67 & 0.37 & -0.46 & 0.67 & 0.37 & \underline{-0.15} & 0.67 & 0.37 & \underline{0.17} & -0.44 & -0.47 \\
 &  & Adaptive & 0.52 & 0.18 & -0.38 & 0.52 & 0.18 & \underline{-0.17} & 0.64 & 0.30 & \textbf{0.12} & -0.43 & 0.49 & 0.20 & \underline{-0.35} & 0.49 & 0.20 & \textbf{-0.14} & 0.67 & 0.37 & \underline{0.17} & \underline{-0.32} & \underline{-0.38} \\
\cmidrule{2-24}
 & \multirow{4}{*}{\shortstack{Episode-\\level}} & ColdStart & 0.44 & 0.08 & -0.34 & 0.47 & 0.09 & -0.19 & 0.47 & 0.10 & -0.01 & -0.54 & 0.49 & 0.09 & -0.38 & 0.54 & 0.16 & -0.19 & 0.53 & 0.14 & 0.01 & -0.56 & -0.55 \\
 &  & GraphRouter & 0.43 & 0.05 & \underline{-0.33} & 0.43 & 0.05 & -0.19 & 0.43 & 0.05 & -0.05 & -0.57 & 0.46 & 0.03 & -0.36 & 0.46 & 0.03 & -0.21 & 0.46 & 0.03 & -0.07 & -0.64 & -0.61 \\
 &  & IRT-Router & 0.43 & 0.06 & \underline{-0.33} & 0.50 & 0.15 & \underline{-0.17} & 0.56 & 0.23 & 0.08 & \underline{-0.42} & 0.47 & 0.07 & -0.36 & 0.52 & 0.18 & -0.17 & 0.59 & 0.29 & 0.12 & -0.41 & -0.42 \\
 &  & RouterDC & 0.47 & 0.10 & -0.36 & 0.48 & 0.11 & -0.19 & 0.48 & 0.10 & -0.01 & -0.56 & 0.55 & 0.14 & -0.42 & 0.57 & 0.17 & -0.20 & 0.58 & 0.13 & -0.01 & -0.63 & -0.60 \\
\cmidrule{2-24}
 & \multirow{5}{*}{\shortstack{Multi-\\turn}} & MTRouter & 0.59 & 0.16 & -0.44 & 0.59 & 0.16 & -0.21 & 0.59 & 0.16 & 0.01 & -0.64 & 0.59 & 0.21 & -0.43 & 0.59 & 0.21 & -0.19 & 0.59 & 0.21 & 0.05 & -0.57 & -0.61 \\
 &  & MTPref & 0.44 & 0.08 & -0.34 & 0.52 & 0.14 & -0.19 & 0.55 & 0.17 & 0.02 & -0.51 & 0.49 & 0.10 & -0.37 & 0.56 & 0.17 & -0.19 & 0.57 & 0.17 & 0.02 & -0.54 & -0.53 \\
 &  & SeqRouter & 0.55 & 0.19 & -0.40 & 0.60 & 0.16 & -0.22 & 0.58 & 0.13 & -0.01 & -0.63 & 0.58 & 0.29 & -0.41 & 0.66 & 0.35 & \underline{-0.15} & 0.60 & 0.16 & 0.01 & -0.55 & -0.59 \\
 &  & DialRouter & 0.52 & 0.11 & -0.40 & 0.51 & 0.12 & -0.19 & 0.50 & 0.08 & -0.03 & -0.62 & 0.53 & 0.20 & -0.38 & 0.56 & 0.19 & -0.19 & 0.54 & 0.14 & 0.01 & -0.56 & -0.59 \\
\cmidrule{3-24}
 &  & \textbf{Ours} & 0.31 & 0.08 & \textbf{-0.23} & 0.43 & 0.14 & \textbf{-0.15} & 0.59 & 0.29 & \underline{0.11} & \textbf{-0.27} & 0.42 & 0.08 & \textbf{-0.32} & 0.52 & 0.22 & \underline{-0.15} & 0.64 & 0.41 & \textbf{0.20} & \textbf{-0.27} & \textbf{-0.27} \\
\midrule
\multirow{12}{*}{\rotatebox{90}{\textbf{SWE-V}}} & \multirow{3}{*}{Heuristic} & Cheapest & 0.36 & 0.52 & \underline{-0.19} & 0.36 & 0.52 & \underline{0.08} & 0.36 & 0.52 & 0.34 & 0.23 & 0.38 & 0.46 & \textbf{-0.21} & 0.38 & 0.46 & 0.04 & 0.38 & 0.46 & 0.29 & 0.12 & 0.18 \\
 &  & Strongest & 0.49 & 0.62 & -0.27 & 0.49 & 0.62 & 0.06 & 0.49 & 0.62 & \underline{0.40} & 0.19 & 0.50 & 0.61 & -0.28 & 0.50 & 0.61 & 0.05 & 0.50 & 0.61 & 0.39 & 0.16 & 0.18 \\
 &  & Adaptive & 0.36 & 0.52 & \underline{-0.19} & 0.36 & 0.52 & \underline{0.08} & 0.49 & 0.62 & \underline{0.40} & \underline{0.29} & 0.38 & 0.46 & \textbf{-0.21} & 0.38 & 0.46 & 0.04 & 0.50 & 0.61 & 0.39 & 0.22 & \underline{0.26} \\
\cmidrule{2-24}
 & \multirow{4}{*}{\shortstack{Episode-\\level}} & ColdStart & 0.36 & 0.52 & \underline{-0.19} & 0.36 & 0.52 & \underline{0.08} & 0.36 & 0.52 & 0.34 & 0.23 & 0.38 & 0.46 & \textbf{-0.21} & 0.38 & 0.46 & 0.04 & 0.38 & 0.46 & 0.29 & 0.12 & 0.18 \\
 &  & GraphRouter & 0.36 & 0.52 & \underline{-0.19} & 0.36 & 0.52 & \underline{0.08} & 0.36 & 0.52 & 0.34 & 0.23 & 0.38 & 0.46 & \textbf{-0.21} & 0.38 & 0.46 & 0.04 & 0.38 & 0.46 & 0.29 & 0.12 & 0.18 \\
 &  & IRT-Router & 0.36 & 0.52 & \underline{-0.19} & 0.36 & 0.52 & \underline{0.08} & 0.36 & 0.52 & 0.34 & 0.23 & 0.38 & 0.46 & \textbf{-0.21} & 0.38 & 0.46 & 0.04 & 0.38 & 0.46 & 0.29 & 0.12 & 0.18 \\
 &  & RouterDC & 0.43 & 0.48 & -0.25 & 0.46 & 0.54 & 0.04 & 0.46 & 0.56 & 0.36 & 0.15 & 0.45 & 0.45 & -0.27 & 0.45 & 0.47 & 0.01 & 0.47 & 0.49 & 0.30 & 0.04 & 0.10 \\
\cmidrule{2-24}
 & \multirow{5}{*}{\shortstack{Multi-\\turn}} & MTRouter & 0.54 & 0.62 & -0.31 & 0.54 & 0.62 & 0.04 & 0.54 & 0.62 & 0.39 & 0.12 & 0.55 & 0.56 & -0.33 & 0.55 & 0.56 & 0.00 & 0.55 & 0.56 & 0.34 & 0.01 & 0.07 \\
 &  & MTPref & 0.36 & 0.43 & -0.20 & 0.43 & 0.50 & 0.04 & 0.50 & 0.54 & 0.33 & 0.17 & 0.39 & 0.37 & \underline{-0.24} & 0.50 & 0.53 & 0.02 & 0.51 & 0.55 & 0.34 & 0.12 & 0.15 \\
 &  & SeqRouter & 0.48 & 0.34 & -0.32 & 0.50 & 0.43 & -0.03 & 0.47 & 0.47 & 0.28 & -0.07 & 0.49 & 0.24 & -0.35 & 0.50 & 0.32 & -0.09 & 0.51 & 0.53 & 0.32 & -0.12 & -0.10 \\
 &  & DialRouter & 0.50 & 0.56 & -0.29 & 0.48 & 0.46 & -0.01 & 0.48 & 0.52 & 0.32 & 0.02 & 0.49 & 0.63 & -0.26 & 0.49 & 0.67 & \underline{0.09} & 0.47 & 0.63 & \underline{0.41} & \underline{0.24} & 0.13 \\
\cmidrule{3-24}
 &  & \textbf{Ours} & 0.35 & 0.59 & \textbf{-0.17} & 0.39 & 0.60 & \textbf{0.10} & 0.42 & 0.65 & \textbf{0.44} & \textbf{0.37} & 0.42 & 0.66 & \textbf{-0.21} & 0.40 & 0.64 & \textbf{0.12} & 0.49 & 0.66 & \textbf{0.43} & \textbf{0.34} & \textbf{0.36} \\
\bottomrule
\end{tabular}
\end{adjustbox}
\vspace{-10pt}
\end{table*}

\section{Limitation and Future Work}
\label{sec:app-limitation}
First, we train ProRe with fixed data and model scale, using the task splits in Appendix~\ref{sec:app-dataset}, following previous work~\citep{mtrouter}. While this suffices for the studied benchmarks, scaling to larger datasets and models towards general application remains future work, but is promising. Second, following prior work~\citep{graphrouter,acl2026task}, we train separate checkpoints for each cost--performance preference. Integrating them into a single preference-conditioned model is left for future work. Although the joint-$\lambda$ ablation in Appendix~\ref{sec:app-results} shows a mild utility drop at the current scale, it will diminish with lots of training data and a bigger model parameter scale.

\end{document}